\documentclass{article}
\usepackage{iclr2027_conference,times}

\usepackage{tikz}
\tikzset{contact icon/.style={x=1em,y=1em,baseline=-0.32em,
  draw=black,line width=0.078em,line cap=round,line join=round}}
\newcommand{\MailIcon}{%
  \tikz[contact icon]{%
    \draw[rounded corners=0.13em] (-0.56,-0.40) rectangle (0.56,0.40);
    \draw (-0.53,0.29) -- (-0.07,-0.04) .. controls (-0.03,-0.07)
      and (0.03,-0.07) .. (0.07,-0.04) -- (0.53,0.29);
  }}
\newcommand{\WebsiteIcon}{%
  \tikz[contact icon]{%
    \draw (0,0) circle[radius=0.51em];
    \draw (0,0) ellipse[x radius=0.225em,y radius=0.51em];
    \draw (-0.51,0) -- (0.51,0);
  }}
\iclrfinalcopy
\newcommand{\PublicationHeader}{%
  \ifnum\value{page}=1\relax
    \raisebox{-7pt}[0pt][0pt]{\resizebox{\headwidth}{!}{\small\scshape
      Accepted for publication at the International Conference on Learning Representations
      \textnormal{\textbf{(ICLR 2027)}}}}%
  \fi}
\let\RegularHeadRule\headrule
\renewcommand{\headrule}{%
  \ifnum\value{page}=1\relax
    \nointerlineskip\vbox to 0pt{\vskip 13pt\color{black!40}\hrule height 0.4pt width\headwidth\vss}%
  \else
    \RegularHeadRule
  \fi}
\AddToHook{cmd/maketitle/after}{\lhead{\PublicationHeader}\vspace{-12pt}}

\author{%
  \begin{tabular}{@{}l@{}}
    \textbf{Zhiyun Deng}\textsuperscript{1,2}, \textbf{Shuo Xing}\textsuperscript{3},
    \textbf{Austin Case}\textsuperscript{1,2}, \textbf{Sichang Su}\textsuperscript{1},
    \textbf{Zeping Liu}\textsuperscript{1}, \textbf{Qian Cao}\textsuperscript{4}, \\
    \textbf{Yutian Pang}\textsuperscript{1}, \textbf{John-Paul Clarke}\textsuperscript{1},
    \textbf{Zhengzhong Tu}\textsuperscript{3}, \textbf{Gengchen Mai}\textsuperscript{1},
    \textbf{Luis Sentis}\textsuperscript{1,2} \\[3pt]
    \normalfont\small \textsuperscript{1}The University of Texas at Austin
    \quad \textsuperscript{2}AIVE AI Systems Inc. \\
    \normalfont\small \textsuperscript{3}Texas A\&M University
    \quad \textsuperscript{4}University of Georgia \\[7pt]
    \normalfont\small
    \href{mailto:zdeng@utexas.edu}{\MailIcon\enspace Email: \texttt{zdeng@utexas.edu}}
    \qquad
    \href{https://uavmapvqa.org}{\WebsiteIcon\enspace Website: \texttt{https://uavmapvqa.org}}
  \end{tabular}%
}

\usepackage[utf8]{inputenc}
\usepackage[T1]{fontenc}
\usepackage{hyperref}
\hypersetup{hidelinks}
\usepackage{url}
\usepackage{booktabs}
\usepackage{amsfonts}
\usepackage{nicefrac}
\usepackage{microtype}
\usepackage{xcolor}

\usepackage{graphicx}
\usepackage{amsmath}
\usepackage{multirow}
\usepackage{enumitem}

\usepackage{pifont}
\newcommand{\cmark}{\ding{51}}
\newcommand{\xmark}{\ding{55}}
\usepackage{wrapfig}

\usepackage[most]{tcolorbox}
\usepackage{tabularx}

\usepackage{colortbl}
\usepackage{array}
\definecolor{uavTableHeader}{HTML}{E9ECF2}
\definecolor{resultBlue}{HTML}{BDDDFB}
\definecolor{uavTableBlue}{HTML}{E3EEFA}
\definecolor{uavTableCol}{HTML}{EFF4FB}
\definecolor{uavTableGray}{HTML}{F6F6F6}
\definecolor{uavTableInk}{HTML}{1F4E79}

\definecolor{uavTablePos}{HTML}{1B7A3D}
\definecolor{uavTableNeg}{HTML}{B03A2E}
\definecolor{uavTableMuted}{HTML}{6B6B6B}

\definecolor{uavTableZS}{HTML}{FCEBC7}

\newcommand{\pos}[1]{\textcolor{uavTablePos}{#1}}
\newcommand{\negv}[1]{\textcolor{uavTableNeg}{#1}}
\newcommand{\hdrrow}{\rowcolor{uavTableHeader}}

\newcolumntype{O}{>{\columncolor{uavTableCol}}c}

\title{UAV-MapVQA: Evaluating Foundation Models on Instance-to-Entity Grounding Question Answering across UAV Imagery and Vector Maps}

\begin{document}

\maketitle

\begin{abstract}

Current aerial perception benchmarks largely evaluate class-level recognition within the image plane, such as detection, counting, and scene understanding, but do not test whether models can ground visual instances to their corresponding real-world entities in a vector map.
This capability is critical for UAV applications that rely on vector maps as compact, structured world knowledge for linking observations to semantics, attributes, and spatial context.
We introduce UAV-MapVQA, the first benchmark for cross-view instance-level grounding and geospatial reasoning between UAV images and vector maps.
The benchmark contains 336K multiple-choice QA pairs generated from 14,000 real-world UAV images collected across 3 countries (USA, China, and Germany) and more than 1,000 km of flights, using an automatic registration and formally verified QA generation pipeline with human validation.
It spans eight tasks across four levels, from cross-view instance–entity grounding and change detection to viewpoint-aware localization and object-centric geospatial reasoning. Each question is provided with two alternative representations of the same vector map—a rendered raster map and a structured entity table—enabling controlled study of how map representation affects cross-view grounding and geospatial reasoning.
Evaluating {15} foundation models (FMs), spanning proprietary and open-weight general-purpose models such as GPT-5.5 and Claude Opus 4.7 as well as domain-specific geospatial FM GeoChat, we find that no zero-shot model exceeds 50\% overall accuracy, against 94.8\% for humans.
Supervised fine-tuning on UAV-MapVQA raises Qwen2.5-VL-32B from 23.0\% to 57.2\%, surpassing all zero-shot models, which confirms that the dataset provides an effective training signal; yet a large gap to humans remains, and aligning the map to the UAV heading shows that orientation errors propagate into downstream reasoning but explain only part of this gap.
{Fine-tuning also raises Gemma 3 27B accuracy from 26.9\% to 50.8\% on Visual and from 30.1\% to 48.5\% on Tabular.}
These findings expose major gaps in cross-view instance grounding and map-conditioned geospatial reasoning, establishing UAV-MapVQA as a new evaluation and training resource for map-aware multimodal intelligence at the intersection of aerial robotics, multimodal learning, and geospatial AI.

\end{abstract}

\section{Introduction}
\suppressfloats[t]

\begin{figure}[t]
  \centering
  \includegraphics[width=1\linewidth]{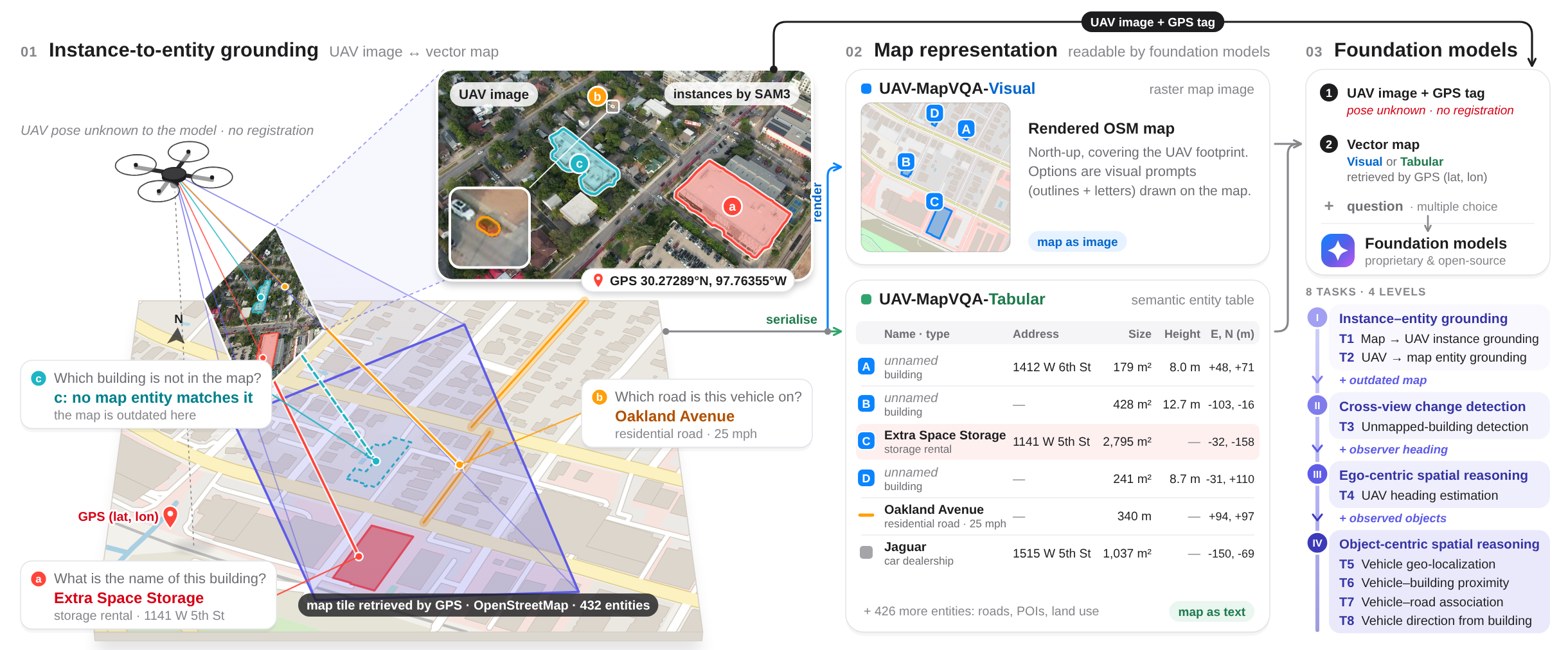}
  \caption{\textbf{UAV-MapVQA asks: can a foundation model ground a drone-observed visual instance to its exact real-world entity in a vector map, and reason using map knowledge?} The left panel illustrates possible applications. The GPS tags in the schematic guide map selection during construction. The evaluation request contains only the UAV image, the map in one of two representations, and a multiple-choice question. The eight evaluated tasks are listed on the right.}
\end{figure}

\looseness=-1 Unmanned aerial vehicles (UAVs) are increasingly supporting tasks such as search-and-rescue, emergency response, infrastructure inspection, urban analytics, traffic monitoring, and law enforcement~\citep{dhaouadiortholoc}. In these applications, recognizing objects purely within the image plane is often insufficient \citep{xia2018dota}: a UAV must often link what it sees to real-world entities represented in a map, such as a specific building, road, or landmark of interest~\citep{deng2026airlock+, zheng2020university, wang2025vecmaplocnet, miyanishi2023cityrefer}. This linkage enables access to map-defined semantics, attributes, and spatial context, such as building function, speed limit, address, topology, or nearby infrastructure~\citep{lobry2020rsvqa}. Such \emph{instance-to-entity grounding} is a prerequisite for many forms of map-aware geospatial reasoning and decision-making in aerial robotics~\citep{kuckreja2024geochat}.

Among available world representations, vector maps are especially important for UAV systems because they provide a compact, structured, and queryable representation of the environment \citep{bai2025geolink}. Unlike raster satellite imagery, vector maps encode explicit geometry, topology, and attributes for entities such as roads, buildings, intersections, and land-use regions. This is particularly useful for edge or onboard deployment, where storage and retrieval efficiency matter. For instance, while a full OpenStreetMap vector map of North America is around 13.3 GB \citep{geofabrik_osm}, the corresponding high-resolution satellite imagery can easily exceed hundreds of terabytes. Beyond compactness, vector maps expose the symbolic and relational structure needed for reasoning about visibility, adjacency, containment, proximity, and legal or functional attributes.

Despite rapid progress in foundation models (FMs) and multimodal spatial reasoning~\citep{xing2025can, dihan2024mapeval, danish2025geobench,liu2026gair,yu2025spatial,bao2026spatial}, current benchmarks for aerial vision largely focus on class-level image understanding tasks such as object detection, segmentation, object counting, scene classification, captioning, visual grounding, or visual question answering over a single image \citep{liu2025aerialvg,kuckreja2024geochat,danish2025geobench,lobry2020rsvqa}. These tasks do not evaluate whether a model can determine which \emph{specific} entity in a map corresponds to a visual instance in a UAV image, especially when the image and map are not explicitly aligned. Likewise, existing instance-recognition benchmarks, such as landmark recognition \citep{weyand2020google}, usually target highly distinctive categories and often rely on instance-specific visual memorization, which does not generalize to common buildings, roads, or urban structures that are visually repetitive and only identifiable through spatial layout and surrounding context. As a result, the ability of FMs to perform cross-view, cross-modal instance grounding between UAV imagery and vector maps remains largely unmeasured.

\looseness=-1 This problem is fundamentally challenging because it requires resolving both the modality gap and spatial misalignment~\citep{tang2025city, lu2026vfm}: UAV images are often captured from oblique viewpoints with arbitrary camera pose, scale, illumination, and partial visibility~\citep{ye2024coarse, deng2026aeromap3d}, whereas maps are typically orthographic, north-up, and vector-encoded~\citep{wang2025vecmaplocnet}, so a model must bridge differences in appearance, projection, orientation, abstraction level, and field of view while distinguishing among many visually similar candidates. Solving the task typically requires combining local appearance cues with global spatial layout, object-to-context relations (e.g., a vehicle relative to a road or building), and map attributes not directly visible in the image—reasoning humans perform naturally but current FMs may not~\citep{kuckreja2024geochat, zhou2026dvgbench}.

To address this gap, we introduce \textbf{UAV-MapVQA}, a benchmark for instance-level grounding and map-based geospatial reasoning between UAV images and vector maps. It contains 336K multiple-choice QA pairs generated through automatic registration and geometric rules from 14,000 aerial images across three countries and over 1,000\,km of flights. It spans eight tasks at four levels: bidirectional instance--entity grounding, change detection, ego-centric heading estimation, and object-centric vehicle-to-map reasoning. Each question has two synchronized map representations from the same OSM data: \textbf{UAV-MapVQA-Visual} (rendered raster) and \textbf{UAV-MapVQA-Tabular} (structured entity table with tags, coordinates, and relations).

Our contributions are as follows.

\begin{itemize}[leftmargin=*,itemsep=1pt, parsep=0pt, topsep=0pt]
\item \textbf{Task formulation.} We formulate instance-to-entity grounding between UAV images and vector maps as a benchmark problem for aerial robotics and geospatial FMs.
\item \textbf{Benchmark.} We present UAV-MapVQA: 336K human-verified multiple-choice QA pairs from 14,000 registered real-world UAV images collected across 3 countries and over 1,000\,km of flights. It spans eight tasks at four levels, from instance--entity grounding and change detection to ego-centric heading estimation and object-centric reasoning, with two synchronized map representations (raster Visual and structured Tabular) for every question.
\item \textbf{Evaluation and training utility.} {We benchmark 15 proprietary, open-weight, and remote-sensing FMs across Visual and Tabular. On Visual, all zero-shot models trail humans by a wide margin, and GeoChat scores near chance. Fine-tuning on UAV-MapVQA improves two sizes each of Qwen2.5-VL and Gemma 3 in both representations. Fine-tuned Qwen2.5-VL-32B surpasses every zero-shot baseline evaluated on the shared Test-0.8K subset, demonstrating the dataset's value as a training signal. Aligning maps to the registered UAV heading shows that orientation errors are a measurable but partial bottleneck, with a substantial performance gap after alignment.}
\end{itemize}

\section{Related Work}

\begin{wraptable}{r}{0.5\columnwidth}
\vspace{-2mm}
\centering
\caption{Comparison with representative datasets. MM: pairs imagery with a separate map modality; Inst.: instance-level; RW Ent.: real-world entity grounding; X-view: requires correspondence across viewpoints; $\sim$: partial support.}
\label{tab:dataset_comparison}
\vspace{2mm}
\scriptsize
\setlength{\tabcolsep}{2pt}
\renewcommand{\arraystretch}{0.88}
\renewcommand{\cmark}{\textcolor{uavTablePos}{\ding{51}}}
\renewcommand{\xmark}{\textcolor{uavTableNeg!70}{\ding{55}}}
\resizebox{0.5\columnwidth}{!}{%
\begin{tabular}{lccccc}
\toprule
\hdrrow\textbf{Benchmark} & \textbf{MM} & \textbf{QA} & \textbf{Inst.} & \textbf{RW Ent.} & \textbf{X-view} \\
\midrule
RSVQA \citep{lobry2020rsvqa} & \xmark & \cmark & \xmark & \xmark & \xmark \\
GeoChat \citep{kuckreja2024geochat} & \xmark & \cmark & $\sim$ & \xmark & \xmark \\
GEOBench-VLM \citep{danish2025geobench} & \xmark & \cmark & $\sim$ & \xmark & \xmark \\
AerialVG \citep{liu2025aerialvg} & \xmark & \xmark & \cmark & \xmark & \xmark \\
DVGBench \citep{zhou2026dvgbench} & \xmark & \xmark & \cmark & \xmark & \xmark \\
Pix2Map \citep{wu2023pix2map} & \cmark & \xmark & \xmark & \xmark & \cmark \\
MapQA \citep{arnold2026mapqa} & \xmark & \cmark & \xmark & \xmark & \xmark \\
\rowcolor{resultBlue}\textbf{UAV-MapVQA (ours)} & \cmark & \cmark & \cmark & \cmark & \cmark \\
\bottomrule
\end{tabular}}
\vspace{-3mm}
\end{wraptable}

\paragraph{UAV Imagery Benchmarks.}
Early aerial-image benchmarks~\citep{ding2021object, waqas2019isaid, hellekes2024vetra, wu2024uavd4l} targeted perception primitives such as detection, segmentation, and tracking, while recent UAV vision-language benchmarks push toward higher-level understanding: VQA-AID~\citep{sarkar2021vqa} studies post-disaster aerial VQA, AerialVG~\citep{liu2025aerialvg} and DVGBench~\citep{zhou2026dvgbench} evaluate aerial visual grounding, GeoText-1652~\citep{chu2024towards} aligns aerial images with language for navigation, and UAVBench~\citep{zhan2026uavbench} and UAVReason~\citep{sun2026uavreason} scale evaluation across low-altitude tasks. All, however, treat drone imagery in isolation, leaving grounding to external maps unexplored.

\paragraph{Map-based and Remote-Sensing Benchmarks.}
Map-based benchmarks such as MapIQ~\citep{srivastava2025mapiq}, MapQA~\citep{arnold2026mapqa}, MapVerse~\citep{bhat2026mapverse}, MapEval~\citep{dihan2024mapeval}, and MSSG~\citep{xing2025can} evaluate MLLMs on map visualizations and geospatial reasoning, but typically treat the map as the sole visual input rather than requiring correspondence with imagery from another viewpoint. Remote-sensing VQA benchmarks---RSVQA~\citep{lobry2020rsvqa}, Prompt-RSVQA~\citep{chappuis2022prompt}, PAN-RSVQA~\citep{chappuis2025pan}---incorporate geographic structure via OSM-derived supervision, prompting, pseudo-annotation, pretraining, or retrieval, but assume georeferenced overhead imagery aligned to global coordinates, unlike UAV observations captured from arbitrary 6-DoF viewpoints, leaving a gap in cross-modal reasoning between UAV images and maps.

\paragraph{Geospatial Reasoning for MLLMs.}
Evaluating and improving MLLMs for geospatial reasoning has attracted growing attention, spanning domain-specific fine-tuning and benchmarking~\citep{kuckreja2024geochat, danish2025geobench, tsujimoto2026geo3dvqa, tong2024eyes}, instance-level recognition~\citep{weyand2020google}, and retrieval- or agent-augmented reasoning over structured geospatial databases~\citep{yu2025spatial, bao2026spatial} (see Appendix~\ref{appendix:detailed_related_work} for an extended discussion). University-1652 and GeoText-1652 study cross-view geo-localization~\citep{zheng2020university, chu2024towards}. Pix2Map retrieves a local road graph from street-level images using a joint image--graph embedding~\citep{wu2023pix2map}. UAV-MapVQA evaluates whether models can match individual visual instances to specific mapped entities and answer questions about their spatial relationships.

\section{The UAV-MapVQA Dataset}
\label{sec:dataset}

\begin{figure}[t]
  \centering
  \includegraphics[width=\linewidth]{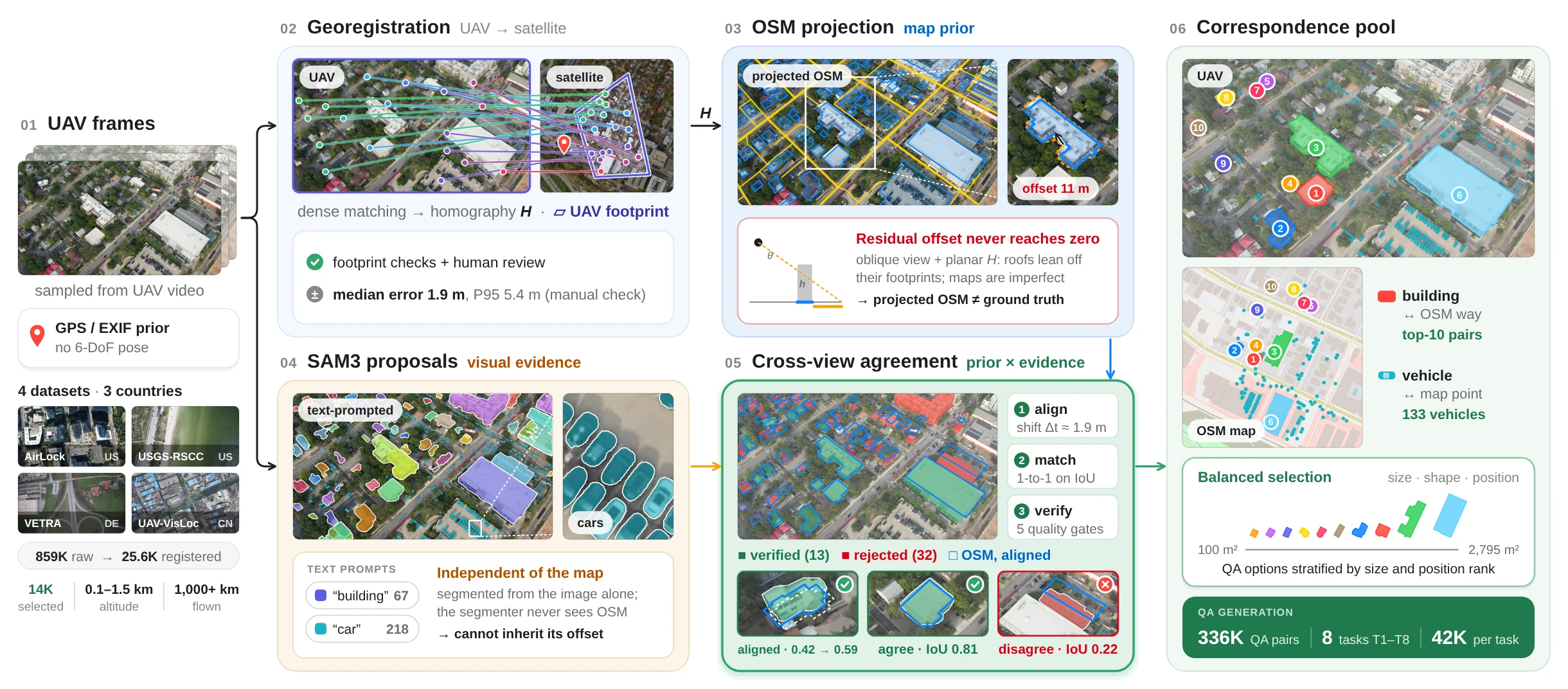}
  \caption{\textbf{UAV-MapVQA construction pipeline.} We sample aerial frames from four sources (01) and register them to satellite imagery (02). Projected OSM footprints have residual offsets (03), while SAM3 detects buildings and cars from the aerial image alone (04). We correct the shared offset, match buildings one-to-one by IoU, and verify the matches (05). Green and red indicate accepted and rejected matches, and blue outlines show aligned OSM footprints. Verified pairs and projected cars support QA generation (06). T4 uses the registered heading.}
  \label{fig:pipeline}
\end{figure}

UAV-MapVQA pairs aerial images with the OpenStreetMap (OSM) vector map of the same area. The benchmark contains 7,000 images from UAV sources and 7,000 from crewed aircraft. Task prompts refer to the aerial input as the UAV image. \textbf{UAV-MapVQA-Visual} renders the map as a raster, while \textbf{UAV-MapVQA-Tabular} serializes the same OSM window as entity tables. The versions share UAV images, question IDs, and answer keys. Map-side references use visual markers or table IDs and coordinates, respectively.

\vspace{-2pt}
\subsection{Problem Definition}
\label{sec:problem}
Each sample is a tuple $(I, M, q, \mathcal{O}, a, p)$, where $I$ is a UAV image, $M$ is the map input for the registered area, $q$ is a natural-language question, $\mathcal{O}$ is the set of answer options, $a \in \mathcal{O}$ (or $a \subseteq \mathcal{O}$ for multi-answer questions) is the ground-truth answer, and $p$ is an optional visual prompt marking the queried instance or candidate options on $I$ and/or $M$. The model predicts $a$ from $(I, M, q, \mathcal{O}, p)$. Both dataset versions derive $M \in \{M_{\mathrm{vis}}, M_{\mathrm{tab}}\}$ from the same OSM data: $M_{\mathrm{vis}}$ is a north-up raster map that preserves geometry and layout, while $M_{\mathrm{tab}}$ lists the same entities, attributes, geometry, and relations as structured text, exposing semantics that the raster only implies.

\vspace{-2pt}
\subsection{Task Design}
\label{sec:task_design}
\looseness=-1 A UAV operating over a mapped area needs to answer operational questions that move from cross-view identification to map-aware action (Figures~\ref{fig:task_examples_t1_t4} and~\ref{fig:task_examples_t5_t8}; construction rules and additional examples in Appendix~\ref{app:task_examples}).
\textbf{Level~I, instance--entity grounding} tests whether the UAV can connect ordinary buildings across the two views: \textbf{T1} gives a dispatcher-specified mapped building that the model must find in the UAV image; \textbf{T2} reverses this, reporting which mapped entity an observed building is.
\textbf{Level~II, change detection} simulates a stale or incomplete map by deleting selected building footprints. \textbf{T3} asks the model to identify all labelled buildings visible in the UAV image that are absent from the edited map.
\textbf{Level~III, ego-centric reasoning} tests orientation relative to the map. \textbf{T4} estimates the compass heading from the bottom toward the top of the UAV image.
\textbf{Level~IV, object-centric reasoning} grounds transient objects visible only in the UAV image: a marked vehicle is localized on the map (\textbf{T5}), linked to the nearest mapped building (\textbf{T6}), assigned to the road it occupies (\textbf{T7}), and described by compass direction from a reference building (\textbf{T8}).
Per-task accuracy shows how performance varies across correspondence, map-update reasoning, heading estimation, and object--map relationships.

\begin{figure}[t]
  \centering
  \includegraphics[width=\linewidth]{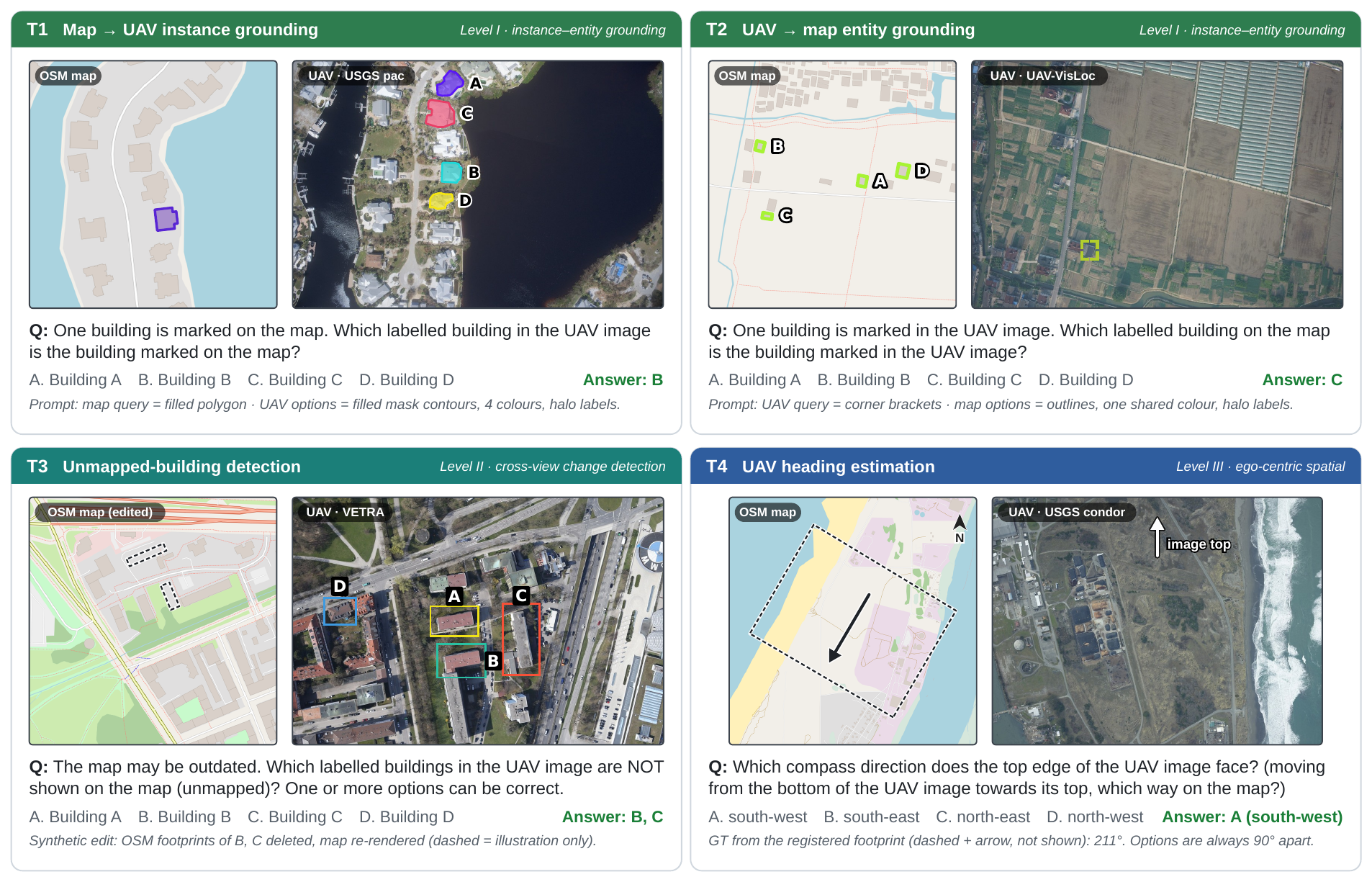}
  \caption{\textbf{Visual task examples for T1--T4.} T1 and T2 match buildings between the map and UAV image in opposite directions. T3 detects buildings removed from the map, and T4 estimates image heading. Dashed overlays in T3 and T4 illustrate ground truth. For Tabular, see Appendix Figure~\ref{fig:task_examples_tabular_t1_t4}.}
  \label{fig:task_examples_t1_t4}
\end{figure}

\vspace{-4pt}
\subsection{Dataset Construction}
\label{sec:construction}

Figure~\ref{fig:pipeline} summarizes the pipeline; each stage is described below.

\looseness=-1 \textbf{Aerial image collection.} We aggregate imagery from four public sources, VETRA~\citep{hellekes2024vetra}, UAV-VisLoc~\citep{xu2024uav}, AirLock~\citep{deng2026airlock+}, and USGS-RSCC~\citep{ritchie2023rscc}, covering urban, suburban, and mixed scenes in three countries (United States, China, Germany) and more than 1{,}000\,km of flights (Appendix~\ref{appendix:uav_image_stats}). Frames carry approximate GPS but not 6-DoF poses. We reduce repeated coverage through source-specific subsampling and spatially stratified frame selection (Appendix~\ref{appendix:uav_image_stats}).
Since cross-view grounding is informative only when an entity must be distinguished from similar neighbours---a scene with one or two buildings can often be solved from presence or coarse position alone---we detect building instances with SAM3~\citep{carion2025sam3}. Building-grounded questions use frames with at least four verified pairs, providing distinct options and anchors for residual offset estimation.

\begin{figure}[t]
  \centering
  \includegraphics[width=\linewidth]{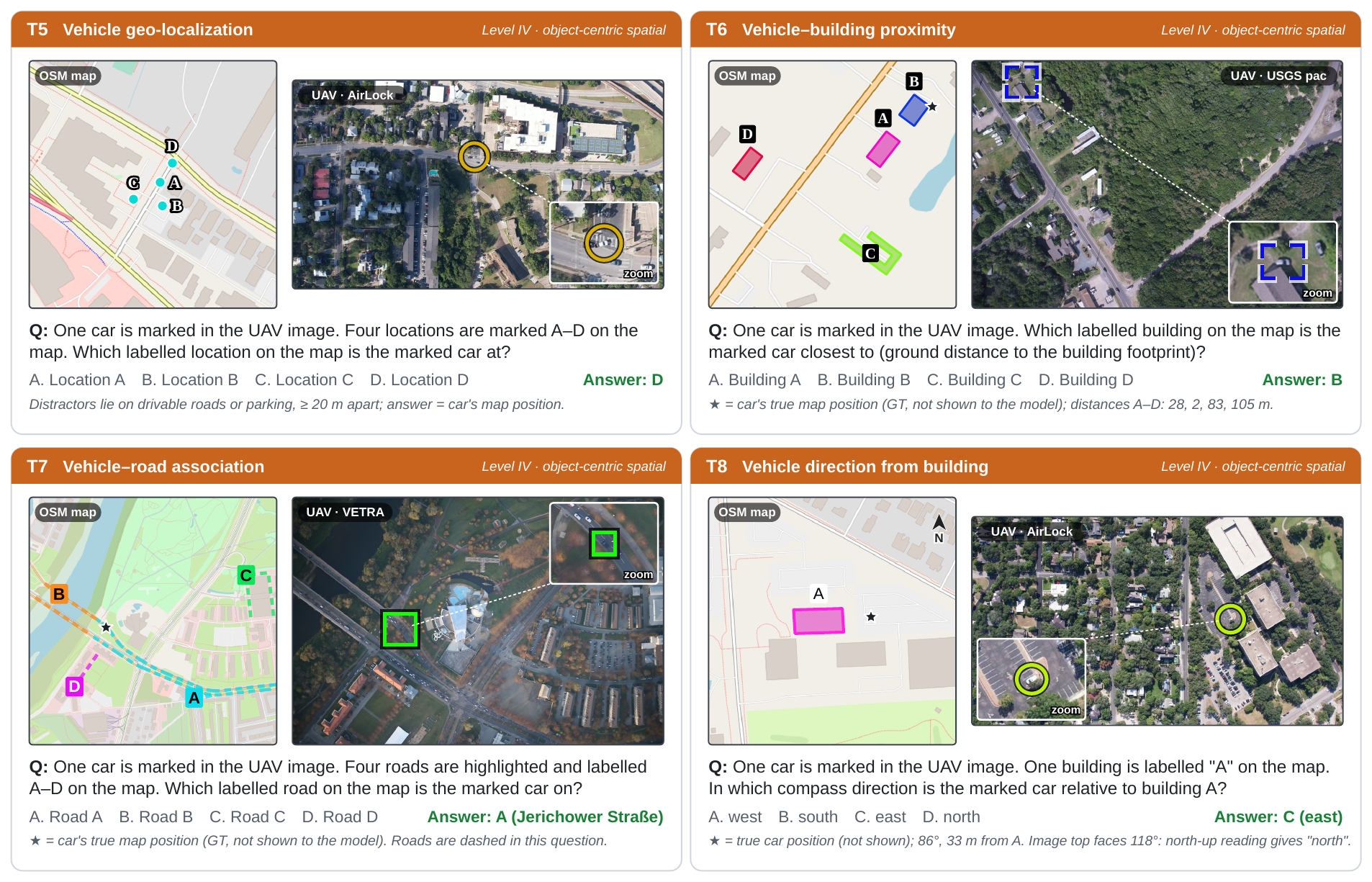}
  \caption{\textbf{Visual task examples for T5--T8.} Each task relates a marked car to its map location (T5), nearest building (T6), road (T7), or compass direction from a reference building (T8). Insets enlarge the cars and stars mark ground-truth locations. For Tabular, see Appendix Figure~\ref{fig:task_examples_tabular_t5_t8}.}
  \label{fig:task_examples_t5_t8}
\end{figure}

\textbf{UAV-to-map registration.} We register each frame to Mapbox Satellite imagery~\citep{mapbox_satellite}: the GPS position selects the basemap region, RoMa~\citep{edstedt2024roma} matches the UAV frame to it, and we estimate a homography from the matches. We filter registrations by inlier count and footprint geometry, then sample 3{,}500 eligible images per source and review overlays in flight order. This yields 14{,}000 image--map pairs with bidirectional pixel--geocoordinate mappings (Appendix Figure~\ref{fig:uav2map}). To quantify residual error, six annotators manually georeferenced a stratified sample of 1{,}440 retained images (10.3\%) in QGIS~\citep{qgis_402} with ground control points: comparing the manual and automatic transformations on a $64\times64$ grid per image gives a median error of 1.9\,m (P25 1.3\,m, P75 2.6\,m, P95 5.4\,m), with 78\%, 93\%, and 99\% of grid points within 3, 5, and 9\,m (Appendix Table~\ref{tab:registration_accuracy}). This suffices for map-window placement and heading estimation, but not by itself for instance labels in dense neighborhoods, where a few metres of residual error, roof--footprint parallax, or relief displacement can move a projected footprint onto an adjacent building.

\textbf{UAV--map pairing.} From Geofabrik OSM extracts~\citep{geofabrik_osm}, we clip for each image a square, north-up map window centred on the registered footprint, with side length $1.2\times$ the footprint's longest extent; the buffer adds context beyond the UAV field of view (e.g., roads and buildings continuing past the image border) and prevents the footprint from being trivially identified by the map boundary. We extract roads, buildings, land use, amenities, waterways, and railways with their geometry and normalized semantic tags: the Visual window is rendered in the OSM Carto style~\citep{openstreetmap_carto}, where road classes differ in colour and width and buildings, land use, water, and railways have distinct fills or patterns, so the raster preserves semantic categories in addition to geometry; the Tabular version serializes the same entities as text with tags, geometry, and relations such as intersection and containment.

\textbf{Reliable cross-view correspondences.} To obtain instance-level correspondences despite residual registration error and roof--footprint misalignment, we avoid treating projected OSM polygons as ground truth. Instead, we combine independent map-based evidence (OSM building polygons projected into the UAV image, the \emph{map prior}) with image-based evidence (SAM3 building masks detected without OSM input, the \emph{visual evidence}) and keep only high-confidence agreements: we estimate the shared per-image offset by cross-correlating the two mask unions, refine it with a RANSAC similarity fit, and match corrected OSM polygons to SAM3 masks one-to-one via Hungarian assignment on IoU. A pair is accepted only if IoU $\geq 0.5$, the SAM3 score is $\geq 0.5$, the match is unique (margin $\geq 0.2$), a second SAM3 mask prompted by the corrected OSM box agrees with the first (IoU $\geq 0.75$), and the mask does not touch the image border; strongly parallaxed, truncated, or ambiguous buildings fail these tests and are dropped rather than mismatched. Images used for building-grounded QA require at least four such pairs, subsequently verified by human annotators (procedure and examples from all four sources in Appendix~\ref{appendix:corr_pool}, Figure~\ref{fig:corr_pool}).

\textbf{Question--answer generation.} T1--T3 draw their building targets and options from the verified pool, with T3 deleting the OSM footprints of $k\in\{1,2,3\}$ labelled options plus 0--2 unmarked decoy buildings before re-rendering or re-serializing the map. T4 uses the UAV heading inferred from the registered footprint (the bearing of the image's top edge), rejecting frames whose heading is unstable across the footprint. For T5--T8, SAM3-detected cars kept only if car-sized are lifted onto the map via the registration and per-image offset correction (error estimated as the median residual of verified building pairs), with answers computed by deterministic geometric predicates: map position, nearest building footprint, carriageway membership, and compass bearing. Distance-based decision margins are at least three times the estimated per-image error. Closed-way building targets and candidates are at least 100\,m$^2$. Distractors are rule-generated to be plausible but verifiably wrong: locations at least $\max(20\,\text{m}, 5\times\text{error})$ away (T5), other verified buildings (T6), other drivable roads stratified by class (T7), and the remaining compass directions (T8). Each image yields three QA variants per task on average by shuffling the selected buildings, roads, vehicles, and distractors, for 42K questions per task and 336K multiple-choice QA pairs in total (construction rules and distractor strategies in Appendix~\ref{app:task_examples}).

\vspace{-4pt}
\subsection{Quality Control}
\label{sec:quality_control}

\textbf{Visual prompting and distractor controls.} To support precise grounding, we mark queried instances and candidate options where needed using randomized colour masks or numeric tags~\citep{yang2023setofmark, cai2024vipllava}. We vary marker colour, fill, line width, and shape, check contrast in CIELAB space, and balance answer positions within tasks. We preserve the original UAV orientation and stratify options by task-specific attributes such as size, centrality, road class, and compass direction (Appendix~\ref{app:task_examples}). Table~\ref{tab:shortcut_heuristics} tests shortcuts tied to option position, colour, size, and centrality.

{\textbf{Manual verification of QA quality.}} The coauthors audited 1,200 QA pairs from the initial Test-3.2K set in a web interface\footnote{\url{https://uavmapvqa.org/verify}} for clarity, unique grounding, prompt correctness, and answer correctness. Before correction, 92.73\% of ratings were \textit{accept}, 3.32\% \textit{minor fix}, 1.58\% \textit{major fix}, and 2.37\% \textit{reject}.
{This QA audit supplements the correspondence-pool check. We corrected mask opacity and CIELAB contrast checks and replaced ambiguous questions with newly sampled pairs (Appendix~\ref{appendix:human_verification}).}

\textbf{Dataset statistics.} UAV-MapVQA totals 14{,}000 aligned aerial image--map pairs and 336K QA pairs across three countries, with 3.34M OSM feature instances across the extracted windows. The benchmark preserves variation in footprint size and map density. Evaluation splits are stratified over sources and tasks (Appendix~\ref{appendix:dataset_statistics}).

\vspace{-4pt}
\section{Experiments}
\label{sec:experiments}
We evaluate whether multimodal FMs can \emph{ground a visual instance in a UAV image to its entity in a vector map} and \emph{reason over the grounded entity using map structure and attributes}. Each question has two representations of the same OSM scene: a rendered raster map (\textbf{UAV-MapVQA-Visual}, $M_{\mathrm{vis}}$) and a structured entity table (\textbf{UAV-MapVQA-Tabular}, $M_{\mathrm{tab}}$). We address three questions:

\begin{itemize}[leftmargin=*,itemsep=0pt, parsep=0pt, topsep=0pt]
    \item \textbf{Q1: Benchmark validity.} Does UAV-MapVQA provide a meaningful evaluation setting that is challenging for current models while remaining reliably solvable by humans?
    \item \textbf{Q2: Map representation.} How do raster and structured maps affect grounding and reasoning, zero-shot and after fine-tuning?
    \item \textbf{Q3: Capability diagnosis.} Does training on UAV-MapVQA improve FMs, and does the orientation discrepancy between the views limit reasoning?
\end{itemize}

\vspace{-4pt}
\subsection{Experimental Protocol}
\label{sec:exp_protocol}
\noindent\textbf{Inputs.}
In Visual, the OSM Carto map and the UAV image (640\,px) carry randomized visual prompts~\citep{yang2023setofmark}. In Tabular, the map is replaced by tables of the same window (tags, normalized boxes, centroids, orientations, junctions), and map-side prompts become row IDs or coordinates (Appendix~\ref{app:task_examples}).

\noindent{\textbf{Train/test splits.}}
{We assign whole scenes to training or test, keeping their image footprints at least 1\,km apart within each source (Appendix~\ref{appendix:uav_image_stats}).}
We evaluate seven higher-cost API models on \textbf{Test-0.8K} (100 questions per task), a subset of \textbf{Test-3.2K} (400 per task), which the other baselines use. We compare groups on the shared subset where scores are available. Visual and Tabular share question IDs, so their comparison is paired. The maximum nominal 95\% binomial half-width is about 4.9 points per task and 1.7 overall on Test-3.2K, and 9.8 and 3.5 on Test-0.8K.
{These intervals assume independent responses. Appendix~\ref{appendix:human_verification} gives a separate sensitivity bound for answer-key errors.}

\noindent\textbf{Prompting and metric.}
All models share one prompt template with zero-shot chain-of-thought (CoT) prompting~\citep{kojima2022zeroshot}: ``\textit{Think step by step, then end with Answer: <letter>.}'' (comma-separated letters for the multi-answer T3). We parse the last \texttt{Answer:} line or a response containing only option letters and separators. Invalid answers and over-length prompts count as incorrect. Models without built-in reasoning decode greedily. We allocate 16K tokens to reasoning-enabled runs and request medium effort where supported (Appendix~\ref{appendix:eval_protocol}). We report exact-match accuracy, averaged over eight tasks. T3 requires an exact set match. Chance is 25\% per single-answer task, 7.1\% on T3 (1 of 14 answer sets), and 22.8\% overall.

\noindent\textbf{Models.}
We evaluate seven higher-cost API models (GPT-5.5~\citep{openai_gpt55_2026}, GPT-5~\citep{openai_gpt5_2025}, Claude Opus 4.7~\citep{anthropic_claude_opus_47_2026}, Claude Sonnet 4.6~\citep{anthropic_claude_sonnet_46_2026}, GPT-4o~\citep{openai_gpt4o_2024}, Claude Haiku 4.5~\citep{anthropic_claude_haiku_45_2025}, GPT-4o Mini~\citep{openai_gpt4o_mini_2024}), {seven} other general-purpose models (Qwen VL Max~\citep{qwen_vl_max_2025}, Qwen VL Plus~\citep{qwen_vl_plus_2025}, Minimax-01~\citep{minimax_01_2025}, Qwen2.5-VL-7B/32B~\citep{bai2025qwen25vl}, {and Gemma 3 12B/27B~\citep{gemmateam2025gemma3}}), and the remote-sensing FM GeoChat~\citep{kuckreja2024geochat} (single-image only, so map and UAV image are placed side by side).
{To test whether UAV-MapVQA provides effective supervision across model families, we fine-tune Qwen2.5-VL-7B/32B on a single A100 (40\,GB) and Gemma 3 12B/27B on H100 (80\,GB) nodes. All four models use 4-bit QLoRA~\citep{dettmers2023qlora} and the same 12.8K-question, scene-disjoint training split (1,600 per task), with one adapter per model and representation.}
{The human evaluation uses Visual questions (Appendix~\ref{appendix:human_verification}).}

\definecolor{resultGray}{HTML}{ECEDEF}

\begin{table}[t]
\centering
\scriptsize
\setlength{\tabcolsep}{4.5pt}\renewcommand{\arraystretch}{0.92}
\newcommand{\resultcolgap}{\hspace{\arrayrulewidth}}
\caption{Accuracy (\%) on \textbf{UAV-MapVQA-Visual}. The first seven proprietary models use Test-0.8K; all other models use Test-3.2K. Base models use zero-shot CoT. Fine-tuned models (FT) use 4-bit QLoRA on our 12.8K training split. Levels: I grounding (T1--T2), II change detection (T3), III ego-centric (T4), IV object-centric (T5--T8). Bold marks the best model score per column. In the Overall column, blue marks the best zero-shot and fine-tuned scores. Chance is the expected accuracy of uniform guessing (25\% on single-answer tasks, 7.1\% on T3, 22.8\% overall).}
\label{tab:results_visual}
\begin{tabular*}{\linewidth}{@{\extracolsep{\fill}}ll!{\resultcolgap}cc!{\resultcolgap}c!{\resultcolgap}c!{\resultcolgap}cccc!{\resultcolgap}c}
\arrayrulecolor{black}\toprule
\textbf{Type} & \textbf{Model} & \textbf{T1} & \textbf{T2} & \textbf{T3} & \textbf{T4} & \textbf{T5} & \textbf{T6} & \textbf{T7} & \textbf{T8} & \textbf{Overall} \\
\midrule
\multirow{9}{*}{Proprietary} & GPT-5.5            & 57.0 & 43.0 & 31.0 & 28.0 & 45.0 & 52.0 & 56.0 & 40.0 & \cellcolor{resultBlue}{44.0} \\
 & GPT-5              & 49.0 & 49.0 & 33.0 & 24.0 & 43.0 & 38.0 & 46.0 & 40.0 & 40.3 \\
 & Claude Opus 4.7    & 53.0 & 34.0 & 33.0 & 30.0 & 49.0 & 46.0 & 50.0 & 28.0 & 40.4 \\
 & Claude Sonnet 4.6  & 45.0 & 47.0 & 28.0 & \textbf{34.0} & 49.0 & 38.0 & 42.0 & 33.0 & 39.5 \\
 & GPT-4o             & 47.0 & 39.0 & 23.0 & 26.0 & 39.0 & 38.0 & 51.0 & 38.0 & 37.6 \\
 & Claude Haiku 4.5   & 35.0 & 32.0 & 19.0 & 33.0 & 22.0 & 30.0 & 37.0 & 27.0 & 29.4 \\
 & GPT-4o Mini        & 32.0 & 32.0 & 10.0 & 26.0 & 25.0 & 26.0 & 31.0 & 29.0 & 26.4 \\
\cmidrule(l){2-11}
 & Qwen VL Max        & 36.8 & 38.5 & 20.3 & 27.3 & 30.8 & 45.0 & 43.5 & 31.8 & 34.2 \\
 & Qwen VL Plus       & 27.0 & 30.0 & 14.0 & 22.5 & 28.5 & 31.0 & 25.8 & 24.3 & 25.4 \\
\midrule
\multirow{6}{*}{Open-weight} & Minimax-01         & 42.8 & 37.0 & 28.3 & 23.5 & 36.0 & 32.3 & 45.0 & 30.0 & 34.3 \\
 & Qwen2.5-VL-32B     & 27.8 & 23.0 & 8.0 & 21.3 & 22.8 & 26.3 & 28.3 & 27.0 & 23.0 \\
 & Qwen2.5-VL-7B      & 30.5 & 26.3 & 12.0 & 20.3 & 26.0 & 26.5 & 28.5 & 20.8 & 23.8 \\
 & {Gemma 3 27B} & 33.3 & 29.8 & 12.0 & 23.3 & 28.0 & 30.3 & 31.8 & 27.0 & {26.9} \\
 & {Gemma 3 12B} & 30.3 & 26.8 & 10.3 & 22.0 & 26.3 & 26.8 & 29.3 & 24.8 & {24.5} \\
 & GeoChat            & 21.0 & 21.0 & 7.5 & 20.8 & 28.3 & 22.8 & 26.8 & 19.0 & 20.9 \\
\midrule
\multirow{4}{*}{Fine-tuned} & Qwen2.5-VL-32B FT  & \textbf{64.3} & \textbf{64.0} & \textbf{58.0} & 33.3 & \textbf{60.8} & \textbf{62.5} & \textbf{71.8} & \textbf{43.0} & \cellcolor{resultBlue}\textbf{57.2} \\
 & Qwen2.5-VL-7B FT   & 56.0 & 51.5 & 30.5 & 30.8 & 51.8 & 62.0 & 57.5 & 40.0 & 47.5 \\
 & {Gemma 3 27B FT} & 59.3 & 55.3 & 41.8 & 32.3 & 55.0 & 60.3 & 62.8 & 40.3 & {50.8} \\
 & {Gemma 3 12B FT} & 53.3 & 47.8 & 28.3 & 30.0 & 48.3 & 57.8 & 54.0 & 37.8 & {44.6} \\
\midrule
\rowcolor{resultGray} & Chance & 25.0 & 25.0 & 7.1 & 25.0 & 25.0 & 25.0 & 25.0 & 25.0 & 22.8 \\
\multirow{-2}{*}{Reference} & \textit{Human}      & 98.9 & 95.6 & 92.2 & 86.7 & 95.0 & 97.8 & 98.9 & 93.3 & 94.8 \\
\bottomrule
\end{tabular*}
\par\vspace{12pt}

\caption{Accuracy (\%) on \textbf{UAV-MapVQA-Tabular}, using the corresponding questions, splits, and model blocks from Table~\ref{tab:results_visual}. $\Delta$ is the overall change from Visual in percentage points (\pos{gain}/\negv{loss}). Tabular inputs exceed GeoChat's context limit. The human study used Visual questions only.}
\label{tab:results_tabular}
\begin{tabular*}{\linewidth}{@{\extracolsep{\fill}}ll!{\resultcolgap}cc!{\resultcolgap}c!{\resultcolgap}c!{\resultcolgap}cccc!{\resultcolgap}cc}
\arrayrulecolor{black}\toprule
\textbf{Type} & \textbf{Model} & \textbf{T1} & \textbf{T2} & \textbf{T3} & \textbf{T4} & \textbf{T5} & \textbf{T6} & \textbf{T7} & \textbf{T8} & \textbf{Overall} & $\boldsymbol{\Delta}$ \\
\midrule
\multirow{9}{*}{Proprietary} & GPT-5.5            & 59.0 & 54.0 & 39.0 & \textbf{42.0} & 47.0 & 54.0 & 57.0 & 37.0 & 48.6 & \pos{$+4.6$} \\
 & GPT-5              & 53.0 & \textbf{64.0} & 47.0 & 29.0 & 44.0 & 52.0 & 53.0 & \textbf{52.0} & \cellcolor{resultBlue}{49.3} & \pos{$+9.0$} \\
 & Claude Opus 4.7    & 48.0 & 44.0 & 34.0 & 35.0 & 49.0 & 48.0 & 47.0 & 36.0 & 42.6 & \pos{$+2.2$} \\
 & Claude Sonnet 4.6  & 50.0 & 43.0 & 25.0 & 28.0 & 43.0 & 51.0 & 37.0 & 36.0 & 39.1 & \negv{$-0.4$} \\
 & GPT-4o             & 40.0 & 43.0 & 20.0 & 24.0 & 38.0 & 37.0 & 41.0 & 32.0 & 34.4 & \negv{$-3.2$} \\
 & Claude Haiku 4.5   & 31.0 & 32.0 & 22.0 & 23.0 & 27.0 & 39.0 & 35.0 & 23.0 & 29.0 & \negv{$-0.4$} \\
 & GPT-4o Mini        & 27.0 & 24.0 & 13.0 & 16.0 & 33.0 & 29.0 & 21.0 & 21.0 & 23.0 & \negv{$-3.4$} \\
\cmidrule(l){2-12}
 & Qwen VL Max        & 40.3 & 38.5 & 17.0 & 26.0 & 33.0 & 40.5 & 41.5 & 28.0 & 33.1 & \negv{$-1.1$} \\
 & Qwen VL Plus       & 26.8 & 29.0 & 10.3 & 24.8 & 28.5 & 28.0 & 28.0 & 23.8 & 24.9 & \negv{$-0.5$} \\
\midrule
\multirow{5}{*}{Open-weight} & Minimax-01         & 46.3 & 42.3 & 32.5 & 22.3 & 33.8 & 34.0 & 40.3 & 33.8 & 35.6 & \pos{$+1.3$} \\
 & Qwen2.5-VL-32B     & 38.0 & 36.5 & 21.3 & 23.5 & 37.3 & 32.8 & 36.8 & 28.3 & 31.8 & \pos{$+8.8$} \\
 & Qwen2.5-VL-7B      & 30.8 & 26.5 & 12.3 & 21.5 & 24.0 & 26.8 & 26.5 & 25.0 & 24.2 & \pos{$+0.4$} \\
 & {Gemma 3 27B} & 37.3 & 34.8 & 18.3 & 24.3 & 34.0 & 31.8 & 34.0 & 26.5 & {30.1} & \pos{$+3.2$} \\
 & {Gemma 3 12B} & 31.3 & 28.8 & 13.0 & 22.3 & 27.8 & 28.0 & 28.3 & 24.8 & {25.5} & \pos{$+1.0$} \\
\midrule
\multirow{4}{*}{Fine-tuned} & Qwen2.5-VL-32B FT  & \textbf{66.0} & 60.3 & \textbf{50.0} & 38.0 & \textbf{56.8} & \textbf{59.3} & \textbf{60.8} & 41.8 & \cellcolor{resultBlue}\textbf{54.1} & \negv{$-3.1$} \\
 & Qwen2.5-VL-7B FT   & 59.0 & 50.0 & 36.3 & 28.3 & 47.0 & 53.0 & 56.5 & 35.8 & 45.7 & \negv{$-1.8$} \\
 & {Gemma 3 27B FT} & 61.3 & 53.8 & 40.3 & 34.3 & 50.0 & 54.3 & 56.3 & 37.8 & {48.5} & \negv{$-2.3$} \\
 & {Gemma 3 12B FT} & 56.3 & 47.3 & 31.8 & 28.3 & 44.0 & 49.8 & 52.3 & 34.0 & {42.9} & \negv{$-1.7$} \\
\bottomrule
\end{tabular*}
\end{table}

\vspace{-4pt}
\subsection{Results and Analysis}
\label{sec:exp_results}

\begingroup
\setlength{\parskip}{3pt}
\noindent\textbf{UAV-MapVQA is challenging but solvable.}
No zero-shot model reaches 50\% overall accuracy. The best scores are 44.0\% on Visual (GPT-5.5, Table~\ref{tab:results_visual}) and 49.3\% on Tabular (GPT-5, Table~\ref{tab:results_tabular}).

\begingroup
\setlength{\intextsep}{3pt}
\setlength{\columnsep}{12pt}
\begin{wraptable}[11]{r}{0.53\linewidth}
\begingroup
\raggedright
\setlength{\abovecaptionskip}{0pt}
\setlength{\belowcaptionskip}{3pt}
\caption{On Visual \mbox{Test-3.2K}, we tested shortcuts based on answer-letter frequency, marker colour, candidate size, and centrality. All score near chance.}
\label{tab:shortcut_heuristics}
\centering\footnotesize
\setlength{\tabcolsep}{2pt}
\renewcommand{\arraystretch}{1.05}
\begin{tabular}{lrr}
\arrayrulecolor{black}\toprule
\textbf{Heuristic} & \textbf{Overall (\%)} & \textbf{vs.\ chance (pp)} \\
\midrule
\rowcolor{resultGray}Random guess (expected) & 22.8 & 0.0 \\
Fixed letter (A--D) & 21.9--24.0 & $-0.9$ to $+1.2$ \\
Fixed colour (best: green) & 22.0--23.4 & $-0.8$ to $+0.6$ \\
Largest candidate & 23.8 & $+1.0$ \\
Most central candidate & 24.3 & \cellcolor{resultBlue}$+1.5$ \\
\bottomrule
\end{tabular}
\par\endgroup
\end{wraptable}
\noindent{\textbf{Shortcut checks.}
The best rule scores 24.3\%, 1.5 points above chance (Table~\ref{tab:shortcut_heuristics}), supporting the benchmark's distractor and marker controls (Section~\ref{sec:quality_control}).}

\noindent{Five of the 15 models stay within 3 points of chance on Visual. Humans reach 94.8\% (nominal 95\% CI 93.5--95.8\%).} T4 (heading) and T8 (compass direction) have the lowest mean zero-shot margins above chance on Visual {(0.5 and 4.3 points, versus 8.2--13.1 for the other tasks).}
\par
\endgroup

\noindent\textbf{Frontier proprietary models lead, but no model family solves the task.}
On Test-0.8K (Appendix Table~\ref{tab:test08}), {Minimax-01 leads the other zero-shot baselines evaluated on that subset.} It trails GPT-5.5 by 10.5 points on Visual and GPT-5 by 13.0 on Tabular, yet outperforms the smaller proprietary models, Claude Haiku 4.5 and GPT-4o Mini.

\noindent\textbf{GeoChat scores near chance.}
GeoChat scores 20.9\% on Visual, 1.9 points below chance. Its single-view satellite training may limit transfer to cross-view grounding, and its 504\,px input canvas reduces each view to about 250\,px. Its remaining context budget is about 2.7K tokens, while the full Tabular prompts for Appendix Figures~\ref{fig:task_examples_tabular_t1_t4} and~\ref{fig:task_examples_tabular_t5_t8} require 8.5K--71K tokens.

\begin{table}[t]
\centering
\setlength{\abovecaptionskip}{0pt}
\setlength{\belowcaptionskip}{3pt}
\renewcommand{\arraystretch}{0.95}
\begin{minipage}[t]{0.34\linewidth}
\raggedright
\caption{Fine-tuned Qwen2.5-VL accuracy (\%) in sparse ($n{=}1{,}708$) and dense ($n{=}1{,}492$) scenes, with median map token counts.}
\label{tab:density}
\centering\scriptsize\setlength{\tabcolsep}{3.6pt}
\begin{tabular}{lcccc}
\arrayrulecolor{black}\toprule
& \multicolumn{2}{c}{\textbf{Visual}} & \multicolumn{2}{c}{\textbf{Tabular}} \\
& \textbf{Sparse} & \textbf{Dense} & \textbf{Sparse} & \textbf{Dense} \\
\midrule
7B FT   & 48.2 & 46.6 & \cellcolor{resultGray}\textbf{51.2} & \cellcolor{resultBlue}39.4 \\
32B FT  & 58.1 & 56.1 & \cellcolor{resultGray}\textbf{60.5} & \cellcolor{resultBlue}46.8 \\
\midrule
\rowcolor{resultGray}Tokens & 529 & 529 & 6.2K & 16.6K \\
\bottomrule
\end{tabular}
\end{minipage}\hfill
\begin{minipage}[t]{0.635\linewidth}
\raggedright
\caption{Accuracy (\%) by map orientation, excluding T4. Rand.\ is the random-rotation control. $\Delta$ is the difference between heading-aligned and north-up maps in points. GPT-5.5 and Opus use 700 questions and Qwen uses 2,800.}
\label{tab:heading}
\centering\scriptsize\setlength{\tabcolsep}{1.8pt}
\begin{tabular}{lccc|ccc|ccc}
\arrayrulecolor{black}\toprule
& \multicolumn{3}{c|}{\textbf{Visual}} & \multicolumn{3}{c|}{\textbf{Visual gain}} & \multicolumn{3}{c}{\textbf{Tabular}} \\
\textbf{Model} & \textbf{N-up} & \textbf{Rand.} & \textbf{Align.} & $\boldsymbol{\Delta_\text{I}}$ & $\boldsymbol{\Delta_\text{II}}$ & $\boldsymbol{\Delta_\text{IV}}$ & \textbf{N-up} & \textbf{Rand.} & \textbf{Align.} \\
\midrule
GPT-5.5          & \cellcolor{resultGray}46.3 & 45.6 & \cellcolor{resultBlue}\textbf{55.0} & $+10.0$ & $+10.0$ & $+7.8$ & \cellcolor{resultGray}49.6 & 48.4 & \cellcolor{resultBlue}\textbf{52.6} \\
Claude Opus 4.7  & 41.9 & 39.1 & 49.9 & $+11.5$ & $+16.0$ & $+4.3$ & 43.7 & 45.0 & 47.9 \\
Qwen2.5-VL-32B   & 23.3 & 22.9 & 24.1 & $+2.4$ & $+0.5$ & $+0.2$ & 33.0 & 31.9 & 35.2 \\
Qwen2.5-VL-7B    & 24.4 & 24.2 & 26.6 & $+2.8$ & $+6.3$ & $+0.9$ & 24.5 & 25.1 & 26.0 \\
\bottomrule
\end{tabular}
\end{minipage}
\end{table}

\noindent\textbf{The two map representations have complementary strengths.}
Tabular makes tags, coordinates, and junctions explicit. In zero-shot evaluation, GPT-5 and GPT-5.5 gain 9.0 and 4.6 points, and Qwen2.5-VL-32B rises from 23.0\% to 31.8\%. The other eleven models evaluated in both formats change by at most 3.4 points (Table~\ref{tab:results_tabular}).
{For Gemma 3, Tabular leads by 1.0 (12B) and 3.2 (27B) points zero-shot, and Visual leads by 1.7 and 2.3 points after fine-tuning.}
After fine-tuning, Visual leads by 1.8 (7B) and 3.1 (32B) points overall {for Qwen2.5-VL, with the advantage coming from dense scenes} (Table~\ref{tab:density}). We call a scene dense or sparse by the number of OSM features in its map window, split at a single dataset-wide threshold chosen with Otsu's method~\citep{otsu1979threshold}: the cut on the feature-count histogram that maximizes the between-class variance of the two groups, so the split follows the data rather than a hand-picked value. The serialized map grows with every entity and needs 2.7$\times$ more tokens in dense scenes, where fine-tuned {Qwen2.5-VL} Tabular models lose 11.8 (7B) and 13.7 (32B) points relative to sparse scenes; the fixed-size raster loses at most 2.0, while Tabular stays ahead in sparse scenes.

{With the Qwen2.5-VL tokenizer, the longest serialized map contains 107K tokens, and all Tabular prompts fit within the 128K window used for Qwen2.5-VL-7B/32B (Appendix~\ref{appendix:eval_protocol}). At 32K, 6.1\% of Tabular prompts would exceed the limit, all in dense scenes such as urban AirLock and high-altitude VETRA tiles with larger footprints. We submit each question with its full serialized map input and count over-length prompts as incorrect.}

{Tabular uses language-independent OSM tags across countries (e.g., \texttt{building=residential}, \texttt{highway=primary}, and \texttt{landuse=industrial}). Local names may appear in \texttt{name} fields or alongside road IDs in T7. Visual conveys feature classes through Carto colours, line widths, and fills. In T7, overlaid markers A--D identify the roads. In both formats, answering the English questions requires no translation of local names. The effect of incidental text, such as signage in UAV images, on model accuracy remains unmeasured.}
\par
\endgroup

\vspace{-4pt}
\subsection{Improving Cross-view Instance--Entity Grounding and Reasoning}
\label{sec:exp_improve}
\noindent{\textbf{Fine-tuning improves both model families.}}
Qwen2.5-VL-32B improves from 23.0\% to 57.2\% on Visual and from 31.8\% to 54.1\% on Tabular, {leading both representations on Test-3.2K} (Tables~\ref{tab:results_visual}--\ref{tab:results_tabular}).
{Gemma 3 27B rises from 26.9\% to 50.8\% on Visual and from 30.1\% to 48.5\% on Tabular. Gemma 3 12B rises from 24.5\% to 44.6\% and from 25.5\% to 42.9\%, respectively. Both Gemma sizes improve on all eight tasks in both representations, with the smallest gains on T4 and T8.}
{On Test-0.8K (Appendix Table~\ref{tab:test08}), fine-tuned Qwen2.5-VL-32B scores 57.1\% on Visual and 54.0\% on Tabular, ahead of the best zero-shot scores in the respective formats by 13.1 points (GPT-5.5) and 4.7 points (GPT-5).}
{Fine-tuned Qwen2.5-VL-32B stays near chance with either view withheld (Appendix Table~\ref{tab:blind}), supporting cross-view grounding for that model. On Visual, it and fine-tuned Gemma 3 27B trail humans by 37.6 and 44.0 points, respectively. T4 and T8 remain their hardest Visual tasks relative to chance.}

\noindent\textbf{Orientation discrepancy is a measurable but partial bottleneck.}
{The weakness on T4 and T8 motivates testing whether the rotation between north-up maps and UAV images contributes to errors on downstream tasks.} We rotate the map to the registered UAV heading: the Visual map is re-rendered from rotated vector data (identical prompts, north arrow), and Tabular coordinates are expressed in the rotated frame with the north bearing stated. Alignment leaves the question, answer, and reasoning steps unchanged and only removes the rotation to be perceived. T4 is excluded (its answer becomes readable), and a random rotation controls for re-rendering.

Alignment raises GPT-5.5 and Claude Opus 4.7 by 8.7 and 8.0 points on Visual and by 3.0 and 4.2 on Tabular. Random rotation stays within 2.8 points of north-up, and the zero-shot Qwen models gain at most 2.2 points from alignment (Table~\ref{tab:heading}). For GPT-5.5 and Opus, Visual gains are largest on Levels~I--II ($+$10.0 to $+$16.0). Gains of 7.8 and 4.3 points on object-centric Level~IV show that orientation also affects downstream reasoning. On north-up maps, their accuracy falls from 54.9\% for images facing within $45^\circ$ of north to 35.8\% for south-facing ones. Alignment shrinks this 19-point gap to 7 points. With the registered heading supplied, GPT-5.5 reaches 55.0\% on these seven Visual tasks, versus 96.0\% for humans.

\begingroup
\setlength{\intextsep}{4pt}
\setlength{\columnsep}{12pt}
\begin{wraptable}[7]{r}{0.57\linewidth}
\centering
\begingroup
\setlength{\belowcaptionskip}{3pt}
\caption{Visual accuracy (\%) by heading noise SD $\sigma$.}
\label{tab:heading_noise}
\footnotesize
\setlength{\tabcolsep}{2.5pt}\renewcommand{\arraystretch}{1.1}
\begin{tabular}{lcccccc}
\arrayrulecolor{black}\toprule
\textbf{Model} & $\boldsymbol{0^\circ}$ & $\boldsymbol{10^\circ}$ & $\boldsymbol{20^\circ}$ & $\boldsymbol{45^\circ}$ & $\boldsymbol{90^\circ}$ & \textbf{Random} \\
\midrule
GPT-5.5            & \cellcolor{resultGray}55.0 & 54.0 & 52.5 & 49.5 & \cellcolor{resultBlue}47.0 & 45.6 \\
Qwen2.5-VL-32B FT  & \cellcolor{resultGray}35.0 & 34.8 & 34.4 & 33.8 & \cellcolor{resultBlue}33.2 & 33.0 \\
\bottomrule
\end{tabular}
\par\endgroup
\end{wraptable}
\leavevmode{We use a fixed subset of Visual questions covering all seven tasks other than T4. For each noise level $\sigma$, we run several evaluations. In each run, we independently draw $\epsilon \sim \mathcal{N}(0,\sigma^2)$ for each question and render its map using the registered UAV heading plus $\epsilon$. Relative to perfect alignment, \mbox{GPT-5.5} loses 1.0 and 2.5 points at $10^\circ$ and $20^\circ$, respectively (Table~\ref{tab:heading_noise}).}

{At $\sigma=90^\circ$, GPT-5.5 approaches the random-rotation control (47.0\% vs.\ 45.6\%). Fine-tuned Qwen2.5-VL-32B loses 1.8 points from $0^\circ$ to $90^\circ$.}
\par
\endgroup

\vspace{-4pt}
\section{Conclusion, Limitations, and Future Work}
\label{sec:conclusion}
We introduced \textbf{instance-to-entity grounding} between UAV images and vector maps and presented \textbf{UAV-MapVQA}: 336K multiple-choice questions from 14,000 aerial images from UAVs and crewed aircraft in three countries, spanning eight tasks at four levels with raster and tabular maps. No zero-shot FM, general-purpose or remote-sensing, reaches 50\% overall accuracy. {Fine-tuning improves both Qwen2.5-VL and Gemma 3 with raster and tabular maps. On Visual questions, both families still trail the human score of 94.8\%. The heading-alignment experiments show that orientation errors propagate to spatial reasoning and explain part of the remaining gap.}

\noindent\textbf{Limitations and future work.}
UAV-MapVQA inherits OSM incompleteness and residual registration error (median 1.9\,m, P95 5.4\,m). To limit ambiguous supervision, we require closed-way building targets and candidates to be at least 100\,m$^2$ and distance-based decision margins to be at least three times the estimated per-image error. T3 simulates map omissions by deleting footprints from the map. Demolition and structural changes are outside its scope. Multiple-choice answers enable exact-match scoring. The entity IDs, geometries, OSM attributes, and reasoning traces can support future free-form tasks such as OSM querying, cross-view heading estimation, and map-aware pretraining.

\subsection*{Acknowledgments}
This work has taken place in the Human Centered Robotics Laboratory
(HCRL) at The University of Texas at Austin and was made possible
by generous gifts from Leo Lion and the Sentis-Ben-Yakar family.

The authors acknowledge the Texas Advanced Computing Center (TACC)
at The University of Texas at Austin for providing computational
resources that have contributed to the research results reported
within this paper. URL: \url{http://www.tacc.utexas.edu}.
The authors also thank AIVE AI Systems for providing computational
resources that supported this research.

\subsection*{AI use statement}
We used generative AI tools to help polish the writing after the authors drafted the manuscript. For figures, AI tools assisted in refining the visual design based on the authors' initial layouts; all visual content, including UAV images, maps, and task examples, is taken from the UAV-MapVQA dataset. QA pairs are generated from templates over OSM geometry and verified correspondences (Section~\ref{sec:construction}), without the use of generative AI. As this work studies foundation models, these models also appear in our experiments as the subjects of evaluation (Section~\ref{sec:exp_protocol}).
We take responsibility for the final content of this work, including text, claims or artifacts produced with the aid of generative AI.

\subsection*{Reproducibility statement}
UAV-MapVQA is built to be released openly. An interactive preview of the benchmark is already available online at \url{https://uavmapvqa.org/}. Section~\ref{sec:construction} and Appendix~\ref{appendix:dataset_construction} describe the full construction pipeline, including UAV sources, sampling, registration, map pairing, correspondence verification, and QA generation, and Appendix~\ref{appendix:registration_accuracy} reports registration accuracy. Section~\ref{sec:exp_protocol} and Appendix~\ref{appendix:eval_protocol} specify models, providers, prompts, decoding, scoring, retry rules, and the fixed-seed stratified test splits. The fine-tuning setup (4-bit QLoRA, 12.8K scene-disjoint split) is given in Section~\ref{sec:exp_protocol}. We will release the dataset, evaluation code, prompt configurations, and fine-tuned model checkpoints.

\appendix

\clearpage
\section{Detailed Related Work}
\label{appendix:detailed_related_work}

\subsection{Aerial Image VQA: From Scene-Level to Image-Space Grounding}

Many geospatial VQA research focused primarily on satellite and
aerial remote sensing (RS) imagery.
Prompt-RSVQA \citep{chappuis2022prompt} pioneered prompting language models with
visual context extracted from RS images, establishing the basic
vision--language interface for the domain.
Subsequent work revealed that general-domain VLMs fail on RS-specific
queries due to the unique challenges of high-resolution imagery, dense
small objects, and diverse scale variation.
GeoChat~\citep{kuckreja2024geochat} addressed this by fine-tuning a
domain-specific RS VLM capable of image-level and region-level dialogue
with spatial coordinate grounding.
GEOBench-VLM~\citep{danish2025geobench} and
Geo3DVQA~\citep{tsujimoto2026geo3dvqa} further established comprehensive
benchmarks evaluating scene understanding, object counting,
localization, and height-aware 3D reasoning, finding that even
state-of-the-art proprietary models achieve well below human
performance.

A key enabler for RS VQA is that nadir-view satellite imagery is
naturally georeferenced: pixel coordinates correspond directly to
geographic coordinates, making map fusion straightforward.
RSVQA~\citep{lobry2020rsvqa} exploited this by deriving question--answer
pairs from OpenStreetMap (OSM) annotations aligned to RS imagery.
PAN-RSVQA~\citep{chappuis2025pan} and GeoLink~\citep{bai2025geolink}
further demonstrated that incorporating structured OSM data during
training and inference consistently improves RS understanding.
Critically, however, grounding in these works remains at the
\emph{semantic or class level}: map entities serve as category-level
supervision rather than as individual geographic instances to be
identified and localized.

UAV imagery introduces an important shift: oblique viewing angles, free
camera rotation, and variable altitude break the direct
pixel-to-coordinate correspondence that makes RS georeference
effortless.
Existing UAV VQA benchmarks~\citep{sarkar2021vqa, guan2025uav,
zhan2026uavbench} cover image-level tasks such as counting, scene
classification, and spatial scene inference, but do not reach
instance-level geographic reasoning.
The most advanced UAV visual grounding benchmarks---AerialVG
\citep{liu2025aerialvg} and DVGBench~\citep{zhou2026dvgbench}---do
achieve instance-level localization and require spatial relation
reasoning (e.g., distinguishing the target vehicle by its position
relative to neighboring objects).
Yet grounding in these works is defined entirely within \emph{image
space}: descriptions use observer-perspective directions (left, right,
above, below) and bounding box outputs are pixel coordinates.
No geographic knowledge is required or tested; the same task could be
solved from an image with all geographic context removed.

In summary, while UAV visual grounding has progressed toward
instance-level image-space localization, \emph{no existing benchmark
requires associating UAV visual instances with persistent geographic
entities in a structured map}---the central challenge our work
addresses.

\subsection{Geographic Grounding across Views and Modalities}

Geographic grounding (i.e., establish correspondences between visual
observations and real-world geographic entities) has been explored most
thoroughly in the autonomous driving domain.
Pix2Map~\citep{wu2023pix2map} formulates the problem of inferring urban
road map topology from ego-view street images as cross-modal retrieval,
learning a joint embedding space for images and map graphs.
This work demonstrates that cross-view geographic grounding between
ground-level imagery and structured maps is feasible, serving as a
proof of concept for the broader problem.
However, Pix2Map targets street-level perspective images under
near-frontal viewing geometry, operates at the \emph{road-segment
level} rather than at the level of individual geographic instances, and
involves no question-answering or reasoning component.

On the UAV side, geo-localization methods such as
GeoText-1652~\citep{chu2024towards}
address the problem of estimating a UAV image's
geo-location by aligning image with spatial-aware text descriptions.
These works confirm that cross-view alignment between UAV imagery and
geographic references is a meaningful and challenging problem, but they
target the localization of the \emph{camera} rather than of individual
objects within the scene, and they produce pose estimates rather than
natural-language answers.

UAV-MapVQA targets a distinct evaluation problem: identifying the
mapped entity that corresponds to a specific UAV observation, then
answering questions about its position or relationships to other
entities in a structured map.

\subsection{Spatial Reasoning and Map Understanding in MLLMs}

Complementary to the grounding literature, a growing body of work
evaluates the spatial reasoning and map understanding capabilities of
multimodal large language models (MLLMs).
\citep{tong2024eyes} systematically identified nine categories of map
understanding failure in current MLLMs, including orientation and
direction, positional and relational context, and viewpoint and
perspective, which are directly relevant to UAV-map reasoning.
MapQA~\citep{arnold2026mapqa} and MapIQ~\citep{srivastava2025mapiq}
introduced large-scale benchmarks for map-based VQA, finding that
SOTA proprietary models answer fewer than half of questions
correctly, with open-source models typically below 30\%.
Spatial-RAG~\citep{yu2025spatial} further showed that LLMs lack
intrinsic spatial computing capabilities and benefit substantially from
retrieval-augmented access to structured geospatial databases.
Spatial-Agent~\citep{bao2026spatial} extends this line by incorporating
GIScience domain knowledge into orchestration for multi-step geographic
reasoning.

On the instance recognition side, fine-grained benchmarks such as
GLDv2~\citep{weyand2020google} and methods such as
AutoVER \citep{xiao2024grounding}  have demonstrated that VLMs can be equipped
with instance-level recognition capabilities, distinguishing specific
real-world entities within a large label space.
IIR-VLM~\citep{shi2026iir}
further improve performance on instances in-context in a zero-shot manner.

These benchmarks primarily evaluate capabilities such as map
understanding, spatial reasoning, and instance recognition separately.
UAV-MapVQA combines them in questions that require grounding UAV
observations in a vector map and reasoning about map geometry and
spatial relationships.

\section{Dataset Construction Details}
\label{appendix:dataset_construction}

\subsection{Aerial Image Statistics}
\label{appendix:uav_image_stats}

\begingroup
\paragraph{Source imagery.}
We combine four sources to cover different locations, flying heights, and image resolutions. Their raw frame counts reflect how the imagery was collected (Table~\ref{tab:uav_frame_retention}). AirLock~\citep{deng2026airlock+} contributes 2.6\,h of DJI Air~2S video from 39 flights at 59.94\,fps. We extract frames at 1\,Hz to reduce temporal redundancy and synchronize them with the flight GNSS logs. VETRA~\citep{hellekes2024vetra} provides 52 sequences captured by airplanes and helicopters at about 1\,Hz, UAV-VisLoc~\citep{xu2024uav} provides nadir stills from 11 flights at 0.2--0.5\,Hz, and USGS-RSCC~\citep{ritchie2023rscc} provides crewed-aircraft stills from 18 PAC surveys and one Condor survey.

\begin{table}[!htbp]
    \centering
    \caption{Frame counts by source and filtering stage. Parentheses give the percentage retained from the preceding stage. Raw counts include decoded AirLock video frames and USGS-RSCC images without published positions.}
    \label{tab:uav_frame_retention}
    \small
    \setlength{\tabcolsep}{3pt}
    \resizebox{\linewidth}{!}{%
    \begin{tabular}{@{}llrrrrrr@{}}
        \toprule
        Source & Country & Raw & Candidates & Registered & Valid geometry & Sampling pool & Retained \\
        \midrule
        VETRA & Germany & 3{,}870 & 3{,}869 (100.0) & 3{,}786 (97.9) & 3{,}508 (92.7) & 3{,}508 (100.0) & 3{,}500 (99.8) \\
        AirLock & United States & 549{,}517 & 7{,}409 (1.3) & 7{,}280 (98.3) & 7{,}011 (96.3) & 7{,}011 (100.0) & 3{,}500 (49.9) \\
        UAV-VisLoc & China & 6{,}774 & 6{,}774 (100.0) & 6{,}386 (94.3) & 5{,}208 (81.6) & 5{,}202 (99.9) & 3{,}500 (67.3) \\
        USGS-RSCC & United States & 298{,}399 & 10{,}683 (3.6) & 10{,}592 (99.1) & 10{,}592 (100.0) & 9{,}862 (93.1) & 3{,}500 (35.5) \\
        \midrule
        Total & 3 countries & 858{,}560 & 28{,}735 (3.3) & 28{,}044 (97.6) & 26{,}319 (93.8) & 25{,}583 (97.2) & 14{,}000 (54.7) \\
        \bottomrule
    \end{tabular}}
\end{table}

\paragraph{Filtering for reliable image--map pairs.}
Before registering USGS-RSCC images, we screen their approximate footprints for enough mapped buildings to support grounding questions and limited overlap with other frames from the same flight. This screen retains 3.8\% of USGS-RSCC frames with published positions. Across all four sources, 91.6\% of registration candidates yield a geometrically valid footprint. We check the projected footprint to catch image--map matches that produce implausible distortions. This check is part of USGS-RSCC registration and accounts for the largest loss in UAV-VisLoc, where 18.4\% of registrations are rejected, mainly for footprint angles outside $[60^\circ,120^\circ]$. We exclude six more UAV-VisLoc frames with unreliable heights above ground. The USGS-RSCC sampling pool contains 9{,}173 PAC and 689 Condor frames with minimum image-centre spacings of 200\,m and 500\,m, respectively, to limit repeated coverage.

\paragraph{Sampling and review.}
We draw 3{,}500 frames per source so that larger collections do not dominate the benchmark. Within each source, we cycle through 1\,km grid cells to spread the sample across locations and prioritize frames with more building anchors within each cell to support building-grounded questions. We review the alignment overlays in flight order to spot visible errors such as drift. Fewer than 1\% of sampled frames are replaced with other eligible frames.

\paragraph{Scene-disjoint train/test split.}
Nearby frames can show the same buildings and roads, even when captured on different flights. To evaluate generalization to new locations, we assign whole scenes to training or test and sample 2{,}800 training and 700 test frames per source. We link two frames when their registered footprints are less than 1\,km apart or when they come from the same flight. Each connected component of these links forms one scene. For USGS-RSCC, we link frames by distance alone so that a single survey spanning hundreds of kilometres can contribute distinct scenes. VETRA has just 3{,}508 eligible frames, so we build scenes from the full pool and select 10 of 26 scenes for test. This leaves 2{,}807 training and 701 test candidates, enough to meet both quotas.

\begin{table}[!htbp]
    \centering
    \caption{Scene-disjoint train/test split. For each test frame, we measure distance to the nearest training footprint and check for intersection with any training footprint. Both measurements use registered image footprints within the same source.}
    \label{tab:uav_scene_split}
    \small
    \begin{tabular}{@{}lrrrrrrr@{}}
        \toprule
        & Frames & Scenes & Shared & \multicolumn{3}{c}{Test-to-train gap (km)} & Test footprints intersecting \\
        \cmidrule(lr){5-7}
        Source & Train / test & All / test & Flights & Min & P5 & Median & any training footprint (\%) \\
        \midrule
        VETRA & 2{,}800 / 700 & 26 / 10 & 0 & 1.61 & 2.83 & 20.5 & 0 \\
        AirLock & 2{,}800 / 700 & 15 / 3 & 0 & 1.00 & 1.09 & 1.4 & 0 \\
        UAV-VisLoc & 2{,}800 / 700 & 10 / 2 & 0 & 3.42 & 4.16 & 6.2 & 0 \\
        USGS-RSCC & 2{,}800 / 700 & 62 / 28 & 19 & 1.79 & 4.32 & 16.5 & 0 \\
        \bottomrule
    \end{tabular}
\end{table}

We measure separation between footprint polygons because large images can cover the same ground even when their centres are far apart. Within each source, test footprints are at least 1\,km from the nearest training footprint and have zero overlap (Table~\ref{tab:uav_scene_split}). The 19 USGS-RSCC surveys contribute geographically separate scenes to both splits. The map windows include context beyond the footprints, so OSM entities may still appear in both splits.

\paragraph{Benchmark frame statistics.}
Equal frame counts give each source the same weight, while flight and grid-cell counts show how broadly those frames are distributed (Table~\ref{tab:uav_benchmark_frames}). Ground sampling distance describes the ground detail represented by each pixel, and footprint area describes how much ground is visible. For example, the median pixel spans 5.4\,cm on the ground in USGS-RSCC and 25.9\,cm in AirLock. Figure~\ref{fig:uav_benchmark_distributions} also shows how these properties vary within each source. The GNSS offset measures how far the registered footprint centre is from the recorded GNSS position. We assess alignment accuracy against manually placed ground control points in Appendix~\ref{appendix:registration_accuracy}.

\begin{table}[!htbp]
    \centering
    \caption{Image and flight statistics of the 14{,}000 benchmark frames. Ground sampling distance (GSD) and footprint area are reported as median [P5, P95], and GNSS offset as median [P90]. Cells count occupied $1\,\mathrm{km}\times1\,\mathrm{km}$ grid cells.}
    \label{tab:uav_benchmark_frames}
    {\small
    \setlength{\tabcolsep}{4pt}
    \begin{tabular*}{\linewidth}{@{\extracolsep{\fill}}lrrrrrrl@{}}
        \toprule
        Source & Images & Flights & Cells & GSD & Footprint & GNSS offset & Years \\
        & & & & (cm/px) & ($10^3$\,m$^2$) & (m) & \\
        \midrule
        VETRA & 3{,}500 & 51 & 111 & 8.2 [3.9, 9.8] & 141 [30, 195] & 37 [61] & 2012--2022 \\
        AirLock & 3{,}500 & 24 & 21 & 25.9 [7.5, 34.5] & 139 [12, 247] & 12 [67] & 2025 \\
        UAV-VisLoc & 3{,}500 & 10 & 217 & 13.4 [8.9, 19.9] & 190 [82, 418] & 24 [52] & 2016--2023 \\
        USGS-RSCC & 3{,}500 & 19 & 578 & 5.4 [4.9, 6.0] & 105 [88, 132] & 20 [40] & 2020--2025 \\
        \midrule
        Total & 14{,}000 & 104 & 927 & 9.4 & 133 & 26 & 2012--2025 \\
        \bottomrule
    \end{tabular*}\par}

    \medskip
    \includegraphics[width=\linewidth]{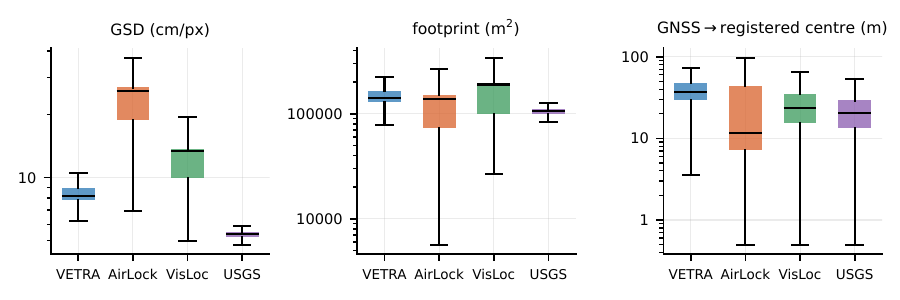}
    \begingroup
    \makeatletter
    \def\@captype{figure}
    \makeatother
    \caption{Distributions over the 14{,}000 benchmark frames. Boxes show the interquartile range (IQR), centre lines mark the median, and whiskers show the range after excluding outliers. All three vertical axes use a log scale.}
    \label{fig:uav_benchmark_distributions}
    \endgroup
\end{table}
\par
\endgroup

\begin{figure}[!htbp]
    \centering
    \includegraphics[width=0.72\linewidth]{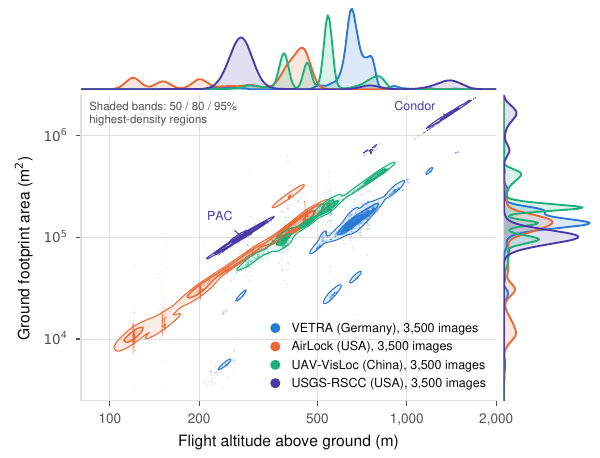}
    \caption{Flight altitude above ground level against ground footprint area for the 14{,}000 sampled frames (3{,}500 per source), on log axes. Shaded bands are the 50\%, 80\%, and 95\% highest-density regions of each source; the margins show the altitude (top) and footprint (right) distributions. Each camera forms a line of slope two, since footprint area scales with the square of altitude. For USGS-RSCC, 2{,}671 footprints are estimated from altitude and therefore lie on the fitted PAC and Condor curves; the other 829 are measured.}
    \label{fig:uav_flight_footprint}
\end{figure}

\begingroup
\paragraph{Flight height and ground coverage.}
We report height above ground level (AGL) because the height of the camera above the terrain helps explain how much ground it sees. For VETRA, UAV-VisLoc, and Condor, we subtract terrain elevation from the recorded flight height using the image metadata for VETRA and AWS Terrain Tiles for the other two. For AirLock, we use the take-off-relative height from the DJI flight log as an approximation. For PAC, we use GPS altitude because the coastal terrain lies within a few metres of sea level. Across the 14{,}000 frames, AGL ranges from 104 to 1{,}508\,m, with a median of 452\,m. Median heights are 397\,m for AirLock, 538\,m for UAV-VisLoc, and 662\,m for VETRA. USGS-RSCC spans two distinct height ranges, with PAC at about 280\,m and Condor at about 1{,}370\,m.

We use the geodesic area enclosed by the four registered image corners when available. For the altitude plot, we estimate 2{,}671 USGS-RSCC footprint areas from flight height (Figure~\ref{fig:uav_flight_footprint}). For a given camera and viewing angle, that area grows approximately with the square of the height above ground. This relationship explains the trends in Figure~\ref{fig:uav_flight_footprint}, where different fields of view lead to different footprint areas at similar heights.
\par
\endgroup

\subsection{Dataset Statistics}
\label{appendix:dataset_statistics}

UAV-MapVQA contains 14{,}000 aligned aerial image--map pairs and 336K multiple-choice QA pairs derived from four public aerial imagery datasets across three countries.

\paragraph{Image footprint and map density.}
We estimate each UAV image's ground coverage from the geo-coordinates of its registered corners and compute the footprint area from geodesic edge lengths. Footprint size varies substantially across source datasets, reflecting differences in flight altitude, camera intrinsics, and acquisition protocol. This variation directly affects the scale of observable entities and the degree of contextual map coverage available for grounding.
Across all image--map pairs, we extract 3.34M OSM feature instances. The entity density is highly uneven, as expected from crowd-sourced maps: dense urban regions contain many roads, buildings, and amenities, while rural or sparsely mapped areas provide fewer and sometimes incomplete entities. We intentionally preserve this heterogeneity rather than artificially equalizing it, because robust UAV--map grounding should operate under realistic variation in map completeness and local scene density.

\paragraph{Question distribution.}
The QA pairs span the eight tasks of Section~\ref{sec:task_design}, from cross-view grounding (T1--T2) and change detection (T3) to ego-centric (T4) and object-centric (T5--T8) spatial reasoning. To prevent the benchmark from being dominated by the easiest high-yield templates, each image generates three QA variants per task on average by shuffling the selected buildings, roads, vehicles, and distractors. This gives 42K questions per task and 336K QA pairs overall.

\paragraph{Answer and source balance.}
Source and task counts are balanced by construction: each source contributes 3{,}500 images, and each task contributes the same number of QA pairs. Answer letters are balanced within each task, and evaluation splits are stratified over both dataset sources and task types.

\subsection{Human Verification}
\label{appendix:human_verification}

{The verification process covers registration, building correspondences, and QA correctness. A separate study measures human accuracy on Visual questions.}

\paragraph{Stage 1: registration filtering by video replay.}
Three coauthors reviewed the registered frames in flight order, replaying each sequence with the projected map overlay. They discarded visible errors such as drift, incorrect homographies, and misaligned basemap tiles that passed the automatic checks described in Section~\ref{sec:construction}. Figure~\ref{fig:uav2map} in Appendix~\ref{appendix:registration_accuracy} shows examples of UAV-to-map registration. To quantify residual error, six annotators independently labelled ground control points (GCPs) for a stratified sample of 1{,}440 images (10.3\% of the 14{,}000 retained frames) in QGIS~\citep{qgis_402}. We compare the manual and automatic transformations on a $64\times64$ grid per image (Table~\ref{tab:registration_accuracy}). Independently detected SAM3 masks help account for residual offsets and identify ambiguous matches (Appendix~\ref{appendix:corr_pool}).

\paragraph{Stage 2: correspondence pool verification.}
The same three coauthors inspected the OSM--SAM3 building correspondences underlying T1--T3 and T5--T8 and discarded shifted or ambiguous pairs that passed the automatic checks (Appendix~\ref{appendix:corr_pool}, Figure~\ref{fig:corr_pool}). The verified pool was used to generate the 3{,}200-question test set and the 12{,}800-question fine-tuning split (Section~\ref{sec:exp_protocol}). We also audited 20\% of the images used for these two splits end to end and found that 98\% were correctly matched.

\newpage
\paragraph{Stage 3: QA rating.}
The same three coauthors audited 1{,}200 QA pairs sampled from the initial Test-3.2K set for clarity, unique grounding in the joint image--map context, prompt correctness, and answer correctness. {Some questions received ratings from multiple coauthors. Before correction, 92.73\% of ratings were \textit{accept}, 3.32\% \textit{minor fix}, 1.58\% \textit{major fix}, and 2.37\% \textit{reject}.}

{Minor- and major-fix cases primarily involved legibility of the randomized marks. For example, a green mask could blend into grass, or a label could be hard to read against the underlying pixels. We corrected these cases by adjusting mask opacity and the parameters of the CIELAB contrast check used to render the marks. The audit found the wording of the fixed question templates clear.}

{We replaced rejected questions with newly sampled pairs to form the final Test-3.2K set. Most rejections came from low-altitude urban AirLock scenes where tall-building parallax undermined grounding. Similar building shapes and symmetric layouts also made some matches ambiguous. The \href{https://uavmapvqa.org/verify}{public test-set viewer} contains all 3{,}200 Visual questions.}

\begin{figure}[!ht]
    \centering
    \includegraphics[width=0.95\linewidth]{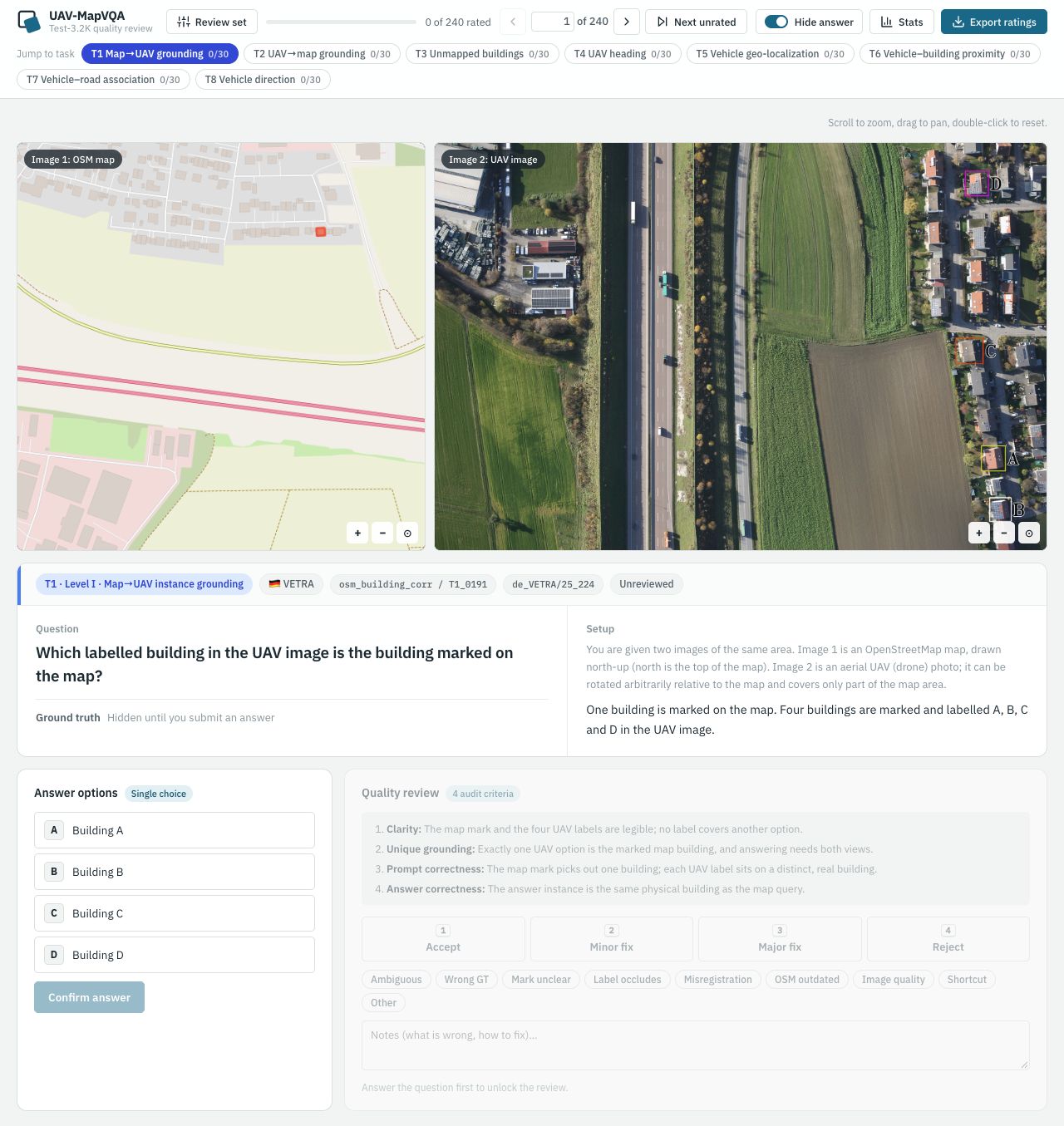}
    \caption[Interface for Visual questions and QA review]{A Visual T1 question in the test-set viewer with \emph{Hide answer} enabled. The lower-right panel records the audit verdict and notes. Most \emph{Minor fix} and \emph{Major fix} verdicts flagged low-contrast masks or hard-to-read labels. We re-rendered these marks after adjusting mask opacity and the parameters of the CIELAB contrast check. Most \emph{Reject} verdicts involved ambiguous matches caused by tall-building parallax, especially in low-altitude AirLock scenes. Similar-looking buildings and symmetric layouts also caused ambiguity. We removed rejected questions and sampled new question--answer pairs to form the final Test-3.2K set of 3{,}200 questions (400 per task). The interface is available at \url{https://uavmapvqa.org/verify}.}
    \label{fig:human_evaluation_interface}
\end{figure}

\begingroup
\paragraph{Sensitivity to residual QA errors.}
With predictions and the scored set held fixed, if at most a fraction $e$ of the questions have an incorrect answer key, correcting those keys can change accuracy by at most $100e$ percentage points and a difference between two accuracies by at most $200e$ points when the bound applies to both scores. For illustration, at $e=0.05$, the 34.2-point fine-tuning gain of Qwen2.5-VL-32B on Visual would remain at least 24.2 points. The 37.6-point difference between the human Visual reference and that fine-tuned model would remain at least 27.6 points under the same assumption for both scored sets. Rankings separated by just a few points and the best zero-shot Tabular score's distance from 50\% are more sensitive. The audit rates describe pre-correction findings, and the test-set confidence intervals in Section~\ref{sec:exp_protocol} quantify sampling uncertainty.

\paragraph{Stage 4: human answerability study.}
Six college students with no role in dataset construction took part in the study. An instruction session introduced the eight tasks and the browser interface, followed by a practice run with sample questions. Practice questions were excluded from scoring. Each participant answered a distinct set of 240 Visual questions, 30 per task, with one minute per question. Participants saw the UAV image, north-up raster map, question, and answer choices. The answer key was hidden during answering, and participants received no feedback during the scored session. Figure~\ref{fig:human_evaluation_interface} shows the public viewer before submission with \emph{Hide answer} enabled.

Each scored question was assigned to one participant, so the study estimates accuracy against the answer key. Estimating inter-participant agreement would require multiple participants to answer the same question. We report nominal 95\% Wilson intervals using 1{,}440 responses overall and 180 per task (Table~\ref{tab:human_accuracy_ci}). The intervals use an independent-response approximation and describe precision at the response level for these six participants.

We recruited non-experts to obtain a reference for readers with ordinary map-reading skills. The Visual tasks draw on familiar skills such as using compass directions and matching landmarks across views, which require no specialized GIS training. The 94.8\% score is the mean accuracy of the six participants after brief task instruction. Accuracy was 86.7\% for UAV heading (T4) and 93.3\% for vehicle compass direction (T8). Humans selected options in an interactive viewer under a time limit, while models produced answers under zero-shot CoT prompting. The model comparison between Visual and Tabular uses shared question IDs (Section~\ref{sec:exp_protocol}).
\par
\endgroup

\begin{table}[!htbp]
    \centering
    \caption{Human accuracy on Visual questions and nominal 95\% Wilson confidence intervals. Each task has 180 scored responses.}
    \label{tab:human_accuracy_ci}
    \renewcommand{\arraystretch}{1.18}
    \begin{tabular*}{\linewidth}{@{\extracolsep{\fill}}lrrrrrrrrr@{}}
        \toprule
        & T1 & T2 & T3 & T4 & T5 & T6 & T7 & T8 & Overall \\
        \midrule
        Accuracy (\%) & 98.9 & 95.6 & 92.2 & 86.7 & 95.0 & 97.8 & 98.9 & 93.3 & 94.8 \\
        95\% CI lower (\%) & 96.0 & 91.5 & 87.4 & 80.9 & 90.8 & 94.4 & 96.0 & 88.7 & 93.5 \\
        95\% CI upper (\%) & 99.7 & 97.7 & 95.3 & 90.9 & 97.3 & 99.1 & 99.7 & 96.1 & 95.8 \\
        \bottomrule
    \end{tabular*}
\end{table}

\clearpage

\subsection{UAV-to-Map Registration Accuracy}
\label{appendix:registration_accuracy}

\begin{table}[!ht]
    \centering
    \caption{Registration error of the automatic UAV-to-map registration against manual GCP georeferencing from the Stage~1 GCP study (Appendix~\ref{appendix:human_verification}; 1{,}440 images, $64\times64$ grid per image, pooled). Left: error quantiles; right: fraction of grid points with error below each threshold.}
    \label{tab:registration_accuracy}
    \vspace{4pt}
    \renewcommand{\arraystretch}{1.32}
    \begin{tabular*}{\linewidth}{@{\extracolsep{\fill}}cccc|ccccc@{}}
    \toprule
    Median & P25 & P75 & P95 & $<$1\,m & $<$3\,m & $<$5\,m & $<$7\,m & $<$9\,m \\
    \midrule
    1.9\,m & 1.3\,m & 2.6\,m & 5.4\,m & 18\% & 78\% & 93\% & 96\% & 99\% \\
    \bottomrule
    \end{tabular*}
\end{table}

\clearpage
\begin{figure}[p]
    \centering
    \includegraphics[width=\linewidth]{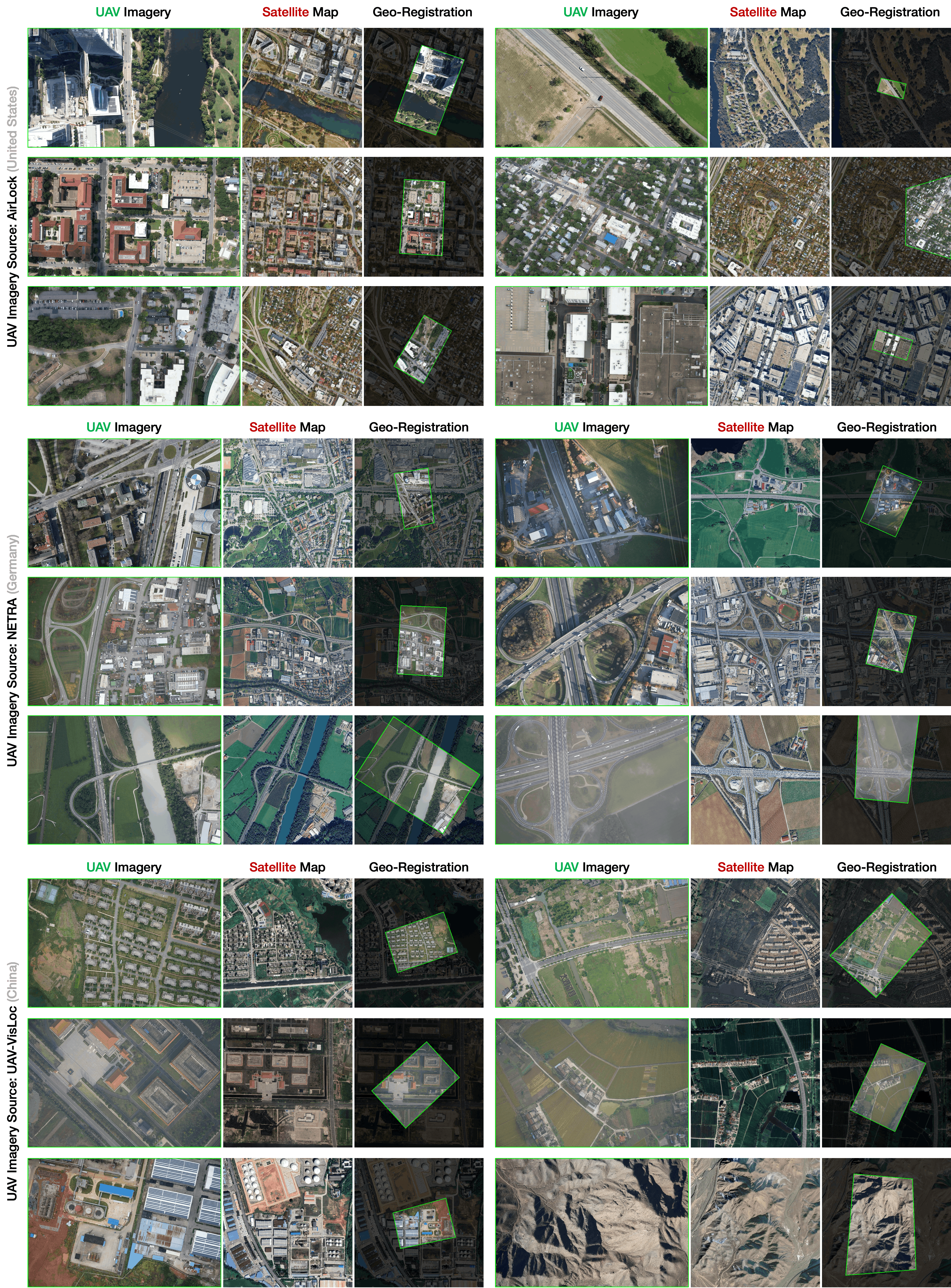}
    \par\vspace{4pt}
    \small\caption{Examples of UAV-to-map registration from the automatic registration and verification pipeline.}
    \label{fig:uav2map}
\end{figure}

\providecommand{\cvroot}{figures/appendix/E_cross_view_correspondence/}

\definecolor{cvInk}{HTML}{1D1D1F}\definecolor{cvSep}{HTML}{D2D2D7}\definecolor{cvRed}{HTML}{D70015}

\newlength{\cvh}\newlength{\cvgap}\newlength{\cvlab}
\setlength{\cvgap}{1.2pt}\setlength{\cvlab}{0.36cm}
\newcommand{\cvimg}[3]{%
  \begin{tikzpicture}[baseline=(i.south)]
    \node[inner sep=0, outer sep=0, anchor=south west] (i) at (0,0) {\includegraphics[height=#1]{\cvroot examples/#2}};
    \if\relax\detokenize{#3}\relax\else
    \node[overlay, anchor=north west, fill=cvInk, fill opacity=0.78, text opacity=1, text=white, rounded corners=1.1pt,
          inner sep=1.3pt, font=\sffamily\bfseries\fontsize{4.8}{5.4}\selectfont]
          at ([xshift=1.8pt, yshift=-1.8pt]i.north west) {#3};\fi
  \end{tikzpicture}}
\newcommand{\cvex}[2]{\cvimg{\cvh}{#1/map.jpg}{#2}\hspace{\cvgap}\cvimg{\cvh}{#1/uav.jpg}{}}
\newcommand{\cvrow}[6]{%
  \setlength{\cvh}{\dimexpr(\linewidth-\cvlab-2\cvgap-6pt)*#2\relax}%
  \noindent\parbox[c]{\cvlab}{\centering\makebox[0pt]{\rotatebox{90}{\parbox{\cvh}{\centering\sffamily
      \fontsize{6.4}{7.2}\selectfont\bfseries\color{cvInk}#1}}}}%
  \raisebox{-0.5\height}{\cvex{#3}{#4}}\hspace{4pt}\raisebox{-0.5\height}{\cvex{#5}{#6}}\par\vspace{2.2pt}}

\clearpage
\subsection{Cross-View Correspondence Pool}
\label{appendix:corr_pool}

\paragraph{Why.}
The ground truth of UAV-MapVQA requires knowing which building in the UAV image corresponds to which building on the map: T1--T3 are built from such pairs, and T5--T8 use their per-image offset to lift vehicles onto the map. Registration alone is not enough. Residual registration error, OSM digitization at ground level, and roof--footprint parallax can shift projected footprints onto neighbouring buildings in dense areas, and OSM may omit visible structures. We therefore keep only building pairs confirmed from both views.

\begin{figure}[!ht]
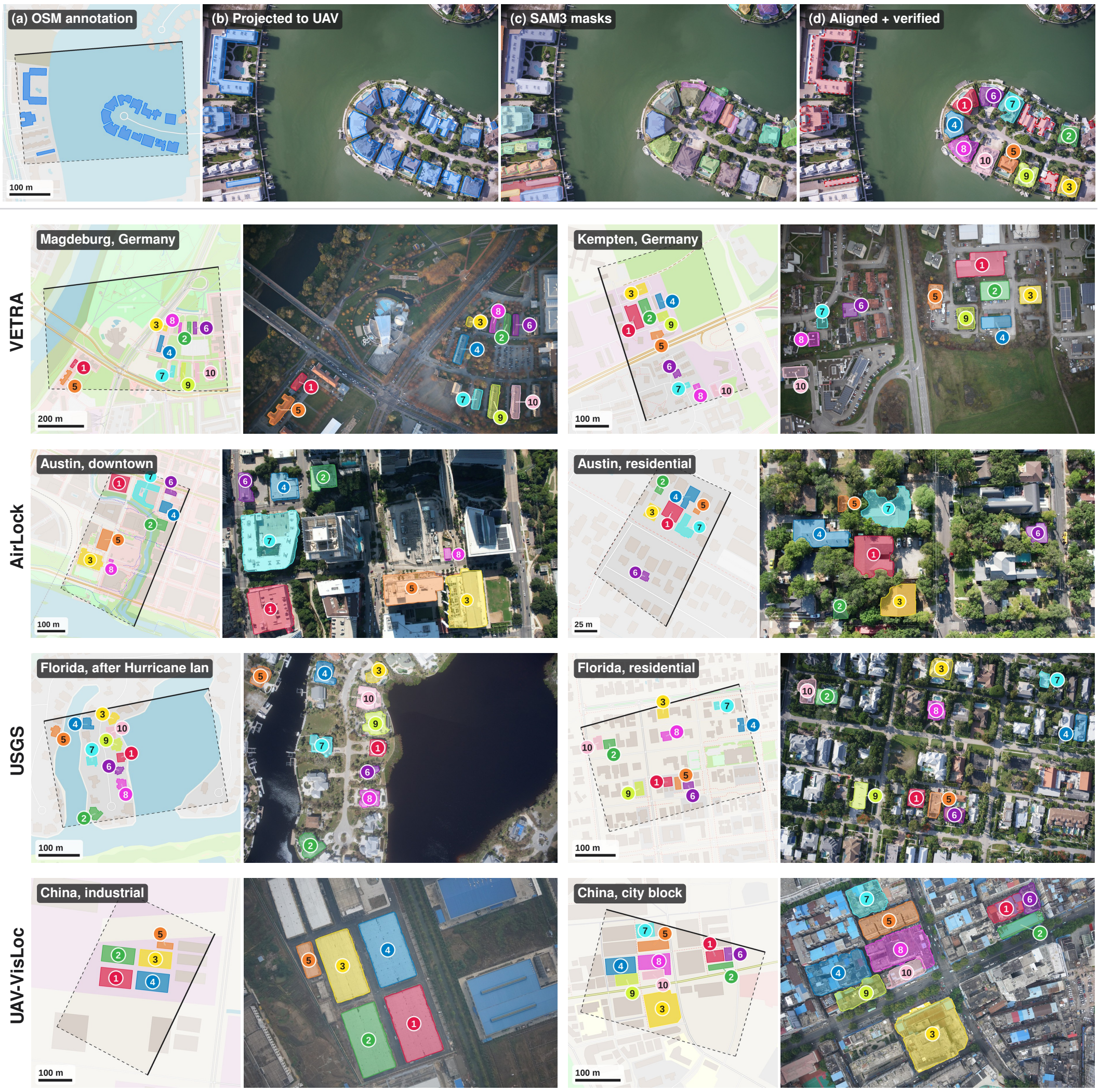

\centering
\setlength{\cvh}{\dimexpr(\linewidth-3\cvgap-2pt)*1000/5494\relax}%
\noindent\cvimg{\cvh}{pipeline/a_map.jpg}{(a) OSM annotation}\hspace{\cvgap}%
\cvimg{\cvh}{pipeline/b_proj.jpg}{(b) Projected to UAV}\hspace{\cvgap}%
\cvimg{\cvh}{pipeline/c_sam.jpg}{(c) SAM3 masks}\hspace{\cvgap}%
\cvimg{\cvh}{pipeline/d_pairs.jpg}{(d) Aligned + verified}\par
\vspace{2.5pt}{\color{cvSep}\hrule height 0.5pt}\vspace{3pt}
\cvrow{VETRA}{1/5}%
  {example01}{Magdeburg, Germany}{example02}{Kempten, Germany}
\cvrow{AirLock}{9/50}%
  {example05}{Austin, downtown}{example06}{Austin, residential}
\cvrow{USGS}{1/5}%
  {example03}{Florida, after Hurricane Ian}{example04}{Florida, residential}
\cvrow{UAV-VisLoc}{1/5}%
  {example08}{China, industrial}{example07}{China, city block}
\vspace{-3pt}
\caption{The cross-view correspondence pool.
\textbf{Top:} the four steps on one image; in (d), {\color{cvRed}red dashed} outlines are matches that were not kept.
\textbf{Bottom:} two pool examples per source dataset. Maps are north-up; the dashed outline is the UAV footprint and the solid edge is the top of the UAV image. UAV images are shown as captured. The same number and colour mark one OSM--SAM3 pair.}
\label{fig:corr_pool}
\end{figure}

\paragraph{How.}
\textbf{(a)}~The OSM building polygons inside the UAV footprint are \textbf{(b)}~projected into the UAV image with the registration homography (Figure~\ref{fig:corr_pool}, top). \textbf{(c)}~SAM3 segments buildings from the text prompt ``building'', independently of OSM. \textbf{(d)}~The offset between polygons and masks is largely shared across the image, so we remove it with a global transform estimated by mask cross-correlation and refined by RANSAC. Corrected polygons and masks are then matched 1-to-1 by Hungarian assignment on IoU. A match is kept only if it is unambiguous and consistent: IoU\,$\geq$\,0.5, a margin\,$\geq$\,0.2 over the runner-up, a confident SAM3 detection, agreement with a second SAM3 mask prompted by the corrected OSM box, and no contact with the image border. Unmapped buildings, buildings cut by the border, and look-alike neighbours are excluded.

\clearpage
\providecommand{\mvroot}{figures/appendix/F_task_examples/}

\definecolor{mvInk}{HTML}{1D1D1F}\definecolor{mvSub}{HTML}{55555A}\definecolor{mvMute}{HTML}{86868B}
\definecolor{mvSep}{HTML}{D2D2D7}\definecolor{mvFill}{HTML}{F5F5F7}\definecolor{mvGreen}{HTML}{1F7A4D}
\definecolor{mvRed}{HTML}{D70015}\definecolor{mvAmber}{HTML}{B25000}\definecolor{mvIndigo}{HTML}{3634A3}
\definecolor{mvOptA}{HTML}{0A84FF}\definecolor{mvOptB}{HTML}{FF9F0A}\definecolor{mvOptC}{HTML}{1FB5C4}
\definecolor{mvOptD}{HTML}{BF5AF2}\definecolor{mvCar}{HTML}{FF2D55}

\newtcolorbox{mvcard}[4]{enhanced, colback=white, colframe=mvSep, boxrule=0.5pt, arc=2.5pt,
  left=5pt, right=5pt, top=3.5pt, bottom=3.5pt, before skip=2pt, after skip=9pt,
  fontupper=\sffamily\scriptsize, fonttitle=\sffamily\scriptsize, coltitle=mvInk, colbacktitle=mvFill,
  titlerule=0.4pt, toptitle=1.6pt, bottomtitle=1.6pt, lefttitle=5pt, righttitle=5pt,
  title={\textbf{#1}\hfill{\color{mvSub}#2\enspace\textperiodcentered\enspace map window #3\,$\times$\,#3%
         \enspace\textperiodcentered\enspace #4}}}
\newcommand{\mvimg}[4]{%
  \begin{tikzpicture}[baseline=(i.south)]
    \node[inner sep=0, anchor=south west] (i) at (0,0) {\includegraphics[width=#1]{#2}};
    \node[anchor=north west, fill=#4, fill opacity=0.82, text opacity=1, text=white, rounded corners=1.1pt,
          inner sep=1.2pt, font=\sffamily\bfseries\fontsize{4.6}{5.2}\selectfont]
          at ([xshift=2pt, yshift=-2pt]i.north west) {#3};
  \end{tikzpicture}}
\newcommand{\mvimages}[4]{%
  \noindent\mvimg{#2\linewidth}{\mvroot #1/map.jpg}{Map\,\textperiodcentered\,model input}{mvInk}\hfill
  \mvimg{#3\linewidth}{\mvroot #1/uav.jpg}{UAV image\,\textperiodcentered\,model input}{mvInk}\hfill
  \mvimg{#4\linewidth}{\mvroot #1/debug.pdf}{Debug\,\textperiodcentered\,not shown}{mvAmber}%
  \par\vspace{2.5pt}}
\newcommand{\mvlabel}[1]{{\bfseries\color{mvInk}#1}\enspace}
\newcommand{\mvq}[1]{{\bfseries #1}}
\newcommand{\mvanswer}[1]{{\bfseries\color{mvGreen}Answer: #1}}
\newcommand{\mvsep}{\par\vspace{2pt}{\color{mvSep}\hrule height 0.4pt}\vspace{2pt}}
\newcommand{\mvbadge}[2]{\tikz[baseline=(b.base)]\node[fill=#1, text=white, rounded corners=0.9pt, inner sep=0.8pt,
  minimum width=5.4pt, font=\sffamily\bfseries\fontsize{4.4}{4.8}\selectfont] (b) {#2};}
\newcommand{\mvtag}[2]{\tikz[baseline=(b.base)]\node[fill=#1, text=white, rounded corners=0.9pt, inner sep=0.8pt,
  font=\sffamily\bfseries\fontsize{4.2}{4.8}\selectfont] (b) {#2};}
\newcommand{\mvremoved}[1]{\leavevmode{\color{mvRed}\itshape #1}}
\newcommand{\mvstar}{{\color{mvCar}\ding{72}}}%
\newcommand{\mvcjk}[2]{\raisebox{-0.14em}{\includegraphics[height=#1]{\mvroot #2}}}
\newcommand{\mvtable}[4]{%
  \par\vspace{1.5pt}{\fontsize{5.1}{6.0}\selectfont\setlength{\tabcolsep}{1.9pt}\renewcommand{\arraystretch}{1.0}%
  \begin{tabularx}{\linewidth}{#1}\toprule #2\midrule #3\bottomrule\end{tabularx}\par
  \if\relax\detokenize{#4}\relax\else\vspace{0.6pt}{\color{mvMute}#4}\par\fi}}

\section{Task Examples}
\label{app:task_examples}
\raggedbottom

We show two examples for each of the eight tasks (Section~\ref{sec:task_design}).
Each example is a card with four parts.
\textbf{(i) Model inputs:} the map and the UAV image exactly as the model receives them in the \emph{Visual} version, with the randomized visual prompts (marker colour, fill, line width, marker shape and label style vary per question); the UAV image is the same in the \emph{Tabular} version.
\textbf{(ii) Prompt and answer:} the task-specific part of the prompt, the options and the ground truth; the shared head and answer instruction are given below.
\textbf{(iii) Tabular version:} the map image is replaced by a serialized table of the same map window (MAP DATA), and each map-side visual prompt becomes text: a row ID for a building or road, or a coordinate for a location. The card gives the prompt text of this version and the table rows the question refers to; the coloured letters in the first column are added for the reader and are not part of the table.
\textbf{(iv) Debug view:} a panel that is never shown to the model and explains the answer from the registration and the verified SAM3$\leftrightarrow$OSM pairs. Common elements are the UAV footprint on the map (dashed; the solid edge is the top edge of the UAV image, and the dot is its top-left corner), option outlines in one colour per letter, the correct option marked with {\color{mvGreen}\ding{51}}, the vehicle lifted to the map (\mvstar), and a zoom on it from the UAV image.
The cards show excerpts of the Tabular inputs. The planned dataset release includes complete prompts and records for both versions.

\begingroup
\paragraph{Shared design rules.}
Table~\ref{tab:qa_tasks} summarizes what each question presents, how we compute the answer, and how we choose distractors. The tasks are designed to combine evidence from both views. The map provides mapped footprints, road topology, and a compass reference. The UAV image shows the scene as captured, including visible roofs, the marked vehicle in T5--T8, and the image orientation to be recovered in T4. We derive labels deterministically from the UAV-to-map registration and, where applicable, verified SAM3--OSM building pairs (Appendix~\ref{appendix:corr_pool}). Distance-based decision margins are at least three times the estimated per-image error. Closed-way building targets and candidates must have an area of at least 100\,m$^2$. We balance answer letters and randomize visual prompts (marker colour, fill, line width, marker shape, label font, and placement) under a CIELAB contrast constraint so that markers and labels remain easy to distinguish from the underlying imagery or map.

Each task uses a fixed prompt template, so the phrasing is consistent across answer choices. The Visual prompts range from 104 words for T8 to 129 for T3, including options and the answer-format instruction.
\par
\endgroup

\paragraph{Prompt structure.}
In the Visual version the map (Image~1) and the UAV image (Image~2) are followed by the text below; in the Tabular version the UAV image is followed by the second head, the task text, the tables and the options.
\begin{tcolorbox}[enhanced, colback=mvFill, colframe=mvFill, boxrule=0pt, arc=2pt, left=4pt, right=4pt, top=2pt, bottom=2pt, fontupper=\sffamily\scriptsize]
\textbf{Visual head (T1--T3):} You are given two images of the same area. Image 1 is an OpenStreetMap map, drawn north-up (north is the top of the map). Image 2 is an aerial UAV (drone) photo; it can be rotated arbitrarily relative to the map and covers only part of the map area.\\
\textbf{Visual head (T4--T8):} \ldots\ Image 2 is an aerial UAV (drone) photo; it is not necessarily north-up (its orientation relative to the map is unknown) and it covers only part of the map area.\\
\textbf{Tabular head:} You are given a map and an aerial UAV (drone) photo of the same area. The map is given as text (MAP DATA below): tables of the OpenStreetMap entities in a north-up square map window. The UAV photo is not necessarily north-up (its orientation relative to the map is unknown) and it covers only part of the map area.\\
$\langle$\emph{task text and question, as in each card}$\rangle$\quad
[Tabular only: \textbf{MAP DATA} (tabular map, replaces the map image). Frame: north-up square map window, $S$\,m $\times$ $S$\,m. Coordinates (x,y) in bbox/centroid columns are normalized 0--1, origin at the top-left (north-west) corner; x increases eastward, y increases southward. \ldots\ Tables \emph{Roads / Railways / Waterways} (id, name, category, tags, length\_m, bbox, centroid, orientation), \emph{Buildings / Areas} (id, name, category, tags, area\_m2, shape\_type, aspect\_ratio, bbox, centroid) and \emph{Topology: junctions} (feature\_a\_id, feature\_a\_name, feature\_b\_id, feature\_b\_name, at).]\\
Options: A.~$\langle\cdot\rangle$ B.~$\langle\cdot\rangle$ C.~$\langle\cdot\rangle$ D.~$\langle\cdot\rangle$ (one per line)\quad
\textbf{Tail:} Answer with the option letter (A, B, C or D) only. \quad (T3: Answer with all correct option letters, separated by commas (e.g.\ ``A, C'').)
\end{tcolorbox}
The tables are serialized from the OSM features that are rendered into the map image, in the normalized pixel frame of that image.
Tags are restricted to a whitelist of semantic keys (road class, speed limit, lanes, building type, address, land use, \ldots), lengths and areas are measured inside the map window, and the drivable ways of one named road form one row, so that every T7 option is one row.
The registered UAV footprint determines the map window. The tables describe OSM features within that window, with no explicit footprint or camera pose fields. For T3 they are serialized from the edited map.

\clearpage
\begin{table}[!ht]
  \centering
  \small
  \renewcommand{\arraystretch}{1.15}
  \setlength{\tabcolsep}{4pt}
  \caption{Task definitions. The map is a north-up OSM rendering (Visual) or its serialized table (Tabular). The UAV image retains its original orientation. The per-image error estimate $\epsilon$ is the median residual of the verified building pairs (Section~\ref{sec:construction}). Distance-based decision margins are at least $3\epsilon$.}
  \label{tab:qa_tasks}
  \begin{tabularx}{\linewidth}{@{}l *{3}{>{\raggedright\arraybackslash}X}@{}}
    \toprule
    \textbf{Task} & \textbf{Question} & \textbf{Ground truth} & \textbf{Distractors and controls} \\
    \midrule
    T1 & One building is marked on the map. Which of four labelled UAV instances matches it?
       & The SAM3 instance matched to the marked OSM footprint.
       & Other verified instances in the same image, spaced by at least 4.5\% of the image width. Answers are stratified by area and centrality rank. \\
    \addlinespace
    T2 & One building is marked in the UAV image. Which of four labelled map footprints matches it?
       & The OSM footprint matched to the marked SAM3 instance.
       & Other verified footprints, with area and centrality ranks measured on the map. Query pairs are distinct from T1. \\
    \addlinespace
    T3 & Four UAV buildings are labelled. Which are missing from the edited map?
       & The exact set of $k\in\{1,2,3\}$ labelled buildings whose footprints were deleted, out of 14 possible sets.
       & Edits also remove 0--2 unlabelled decoy footprints and overlapping OSM features. \\
    \addlinespace
    T4 & Given an unmarked map and UAV image, which compass direction does the image's top edge face?
       & The top-edge bearing from the homography at the image centre, rounded to the nearest of eight compass directions.
       & The four options are spaced by $90^\circ$. Retained frames have heading spread $\leq 10^\circ$ and lie within $20^\circ$ of an eight-way direction. \\
    \addlinespace
    T5 & One car is marked in the UAV image. Which of four map locations corresponds to it?
       & The car's position projected into map coordinates.
       & Candidates lie on road centrelines or in parking lots, within 90\,m of the car and at least $\max(20\,\mathrm{m},5\epsilon)$ apart. Some share the answer's road. \\
    \addlinespace
    T6 & One car is marked in the UAV image. Which of four labelled map buildings is closest to it?
       & The nearest OSM footprint among all mapped buildings, within 30\,m and also nearest in the UAV image.
       & Verified buildings are at least 5\,m apart. The runner-up distance is at least 1.5 times the answer distance and exceeds it by $\max(4\,\mathrm{m},3\epsilon)$ or more. \\
    \addlinespace
    T7 & One car is marked in the UAV image. Which of four highlighted map roads is it on?
       & The road whose carriageway contains the car, with car alignment within $25^\circ$ and support from a SAM3 road mask.
       & Away from junctions, the car is at least 30\,m from other roads. Distractors can share the answer's class. Major roads are capped at 35\% of answers. \\
    \addlinespace
    T8 & One car is marked in the UAV image. In which compass direction is it from building A on the map?
       & The cardinal sector (N, E, S, W) containing the bearing from A to the car.
       & The car is 3--40\,m from A with no intervening building. The bearing is at least $22.5^\circ$ from a sector boundary after accounting for error. \\
    \bottomrule
  \end{tabularx}
\end{table}

\clearpage
\begingroup
\subsection{What the Questions Are About}
\label{app:qa_entities}

Figure~\ref{fig:qa_wordclouds} summarizes the OSM entities referenced by the eight tasks in Test-3.2K. Residential and service roads, footways, parking, and residential land use recur across the panels. These features give models local geometry to match across the two views, such as the arrangement of a candidate building relative to nearby roads and footprints.

\begin{figure}[!ht]
  \centering
  \includegraphics[width=\linewidth]{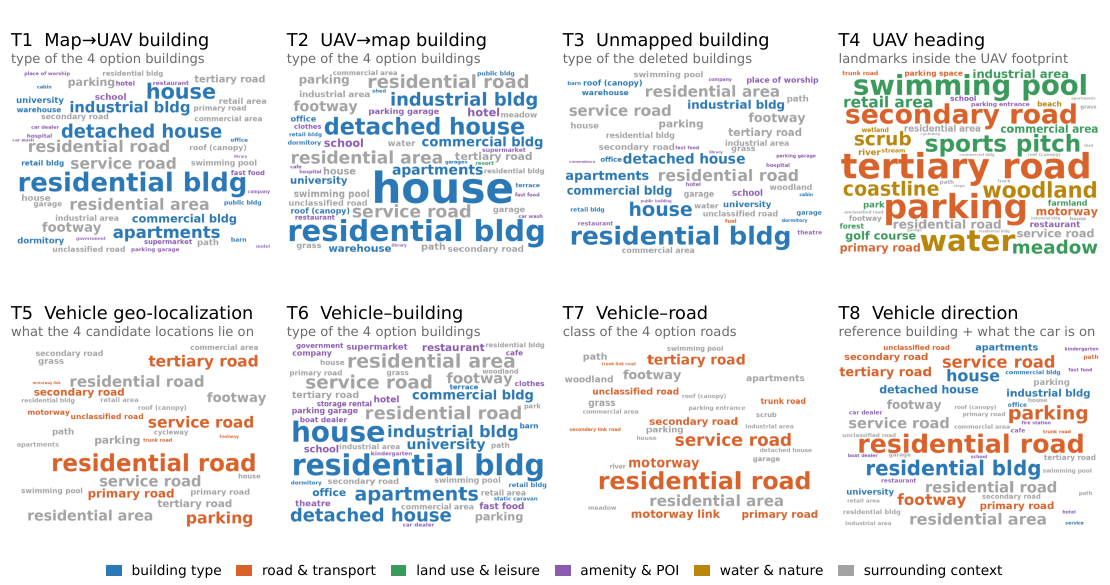}
  \caption{OSM tags of task-relevant entities (colour) and surrounding map features (grey), based on 400 questions per task. Word size reflects frequency within each group in a panel, and colour identifies the tag category. T1, T2, and T6 count the four building options. T3 counts all deleted buildings, including unlabelled decoys. T4 counts non-building landmarks once per UAV image, excluding minor ways and generic residential land use. T5 counts the road class or parking lot at each candidate location, T7 the class of each option road, and T8 the reference building and the feature beneath the car. Building labels summarize tagged types or uses. Buildings tagged only \texttt{building=yes} are omitted (63--67\% per building-related task). Grey features are counted once per question within 50\,m of option buildings (T1--T3), candidate locations (T5), or the marked car (T6--T8). In T4, grey denotes buildings and minor ways within the footprint. Grey words are scaled down to emphasize task-relevant tags.}
  \label{fig:qa_wordclouds}
\end{figure}

\textbf{Buildings (T1--T3, T6, T8).} Housing dominates the specific building tags, followed by industrial and commercial uses. Schools, universities, hotels, and places of worship appear less often. The deleted buildings in T3 have a similar mix of tagged types to the options in T1 and T2, so cross-view comparison typically relies on the shapes and positions of ordinary buildings.

\textbf{Scene landmarks (T4).} Features that can help establish heading include tertiary roads (55\% of footprints), secondary roads (31\%), parking lots (50\%), water (38\%), swimming pools (33\%), sports pitches (31\%), woodland (28\%), and coastline (22\%).

\textbf{Vehicle locations (T5, T8).} Residential, service, and tertiary roads and parking lots are common candidate or vehicle locations. In T5, 147 of 1{,}200 distractor locations are in parking lots, so these are plausible locations for both the car and alternative answers.

\textbf{Road options (T7).} Service and residential roads account for 53\% of options, while motorways and motorway links account for 15\%. In 62\% of questions, at least one distractor shares the answer's OSM road class, so resolving those questions requires locating the car more precisely.
\par
\endgroup

\clearpage
\subsection{Task Overview: Tabular Version}
\label{app:tabular_overview}
\begin{figure}[!ht]
  \centering
  \includegraphics[width=1.0\linewidth]{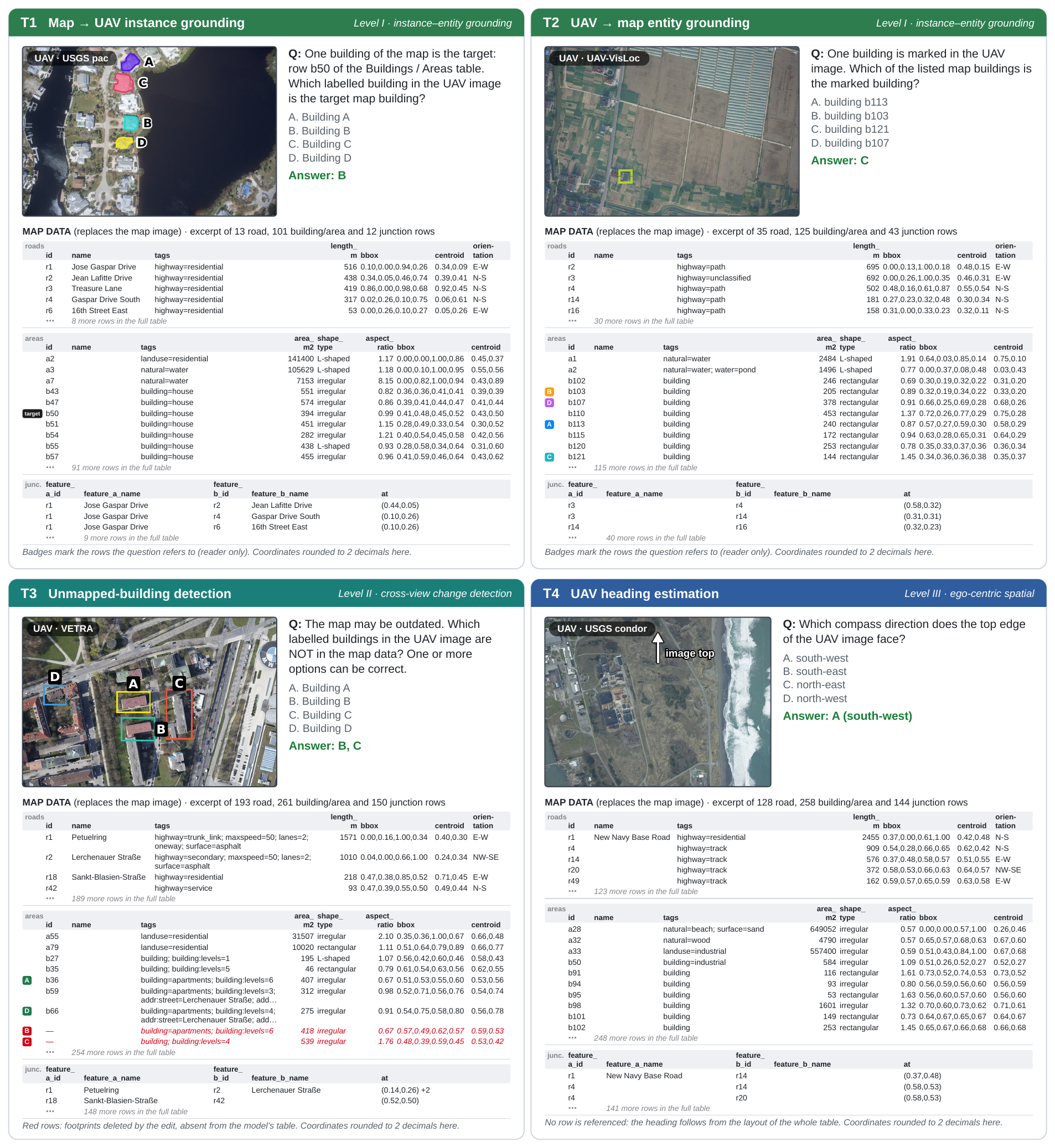}
  \caption{The questions of Figure~\ref{fig:task_examples_t1_t4} (T1--T4) in the Tabular version. Each card shows the UAV image with the question's visual prompts, the Tabular question, the options, the answer and an excerpt of the MAP DATA tables: the rows the question refers to plus nearby context rows, with coordinates rounded to two decimals (three in the model's tables). The model receives the full tables. Badges next to the rows and the red rows (T3: footprints deleted by the edit, absent from the model's table) are for the reader only.}
  \label{fig:task_examples_tabular_t1_t4}
\end{figure}

\begin{figure}[p]
  \centering
  \includegraphics[width=1.0\linewidth]{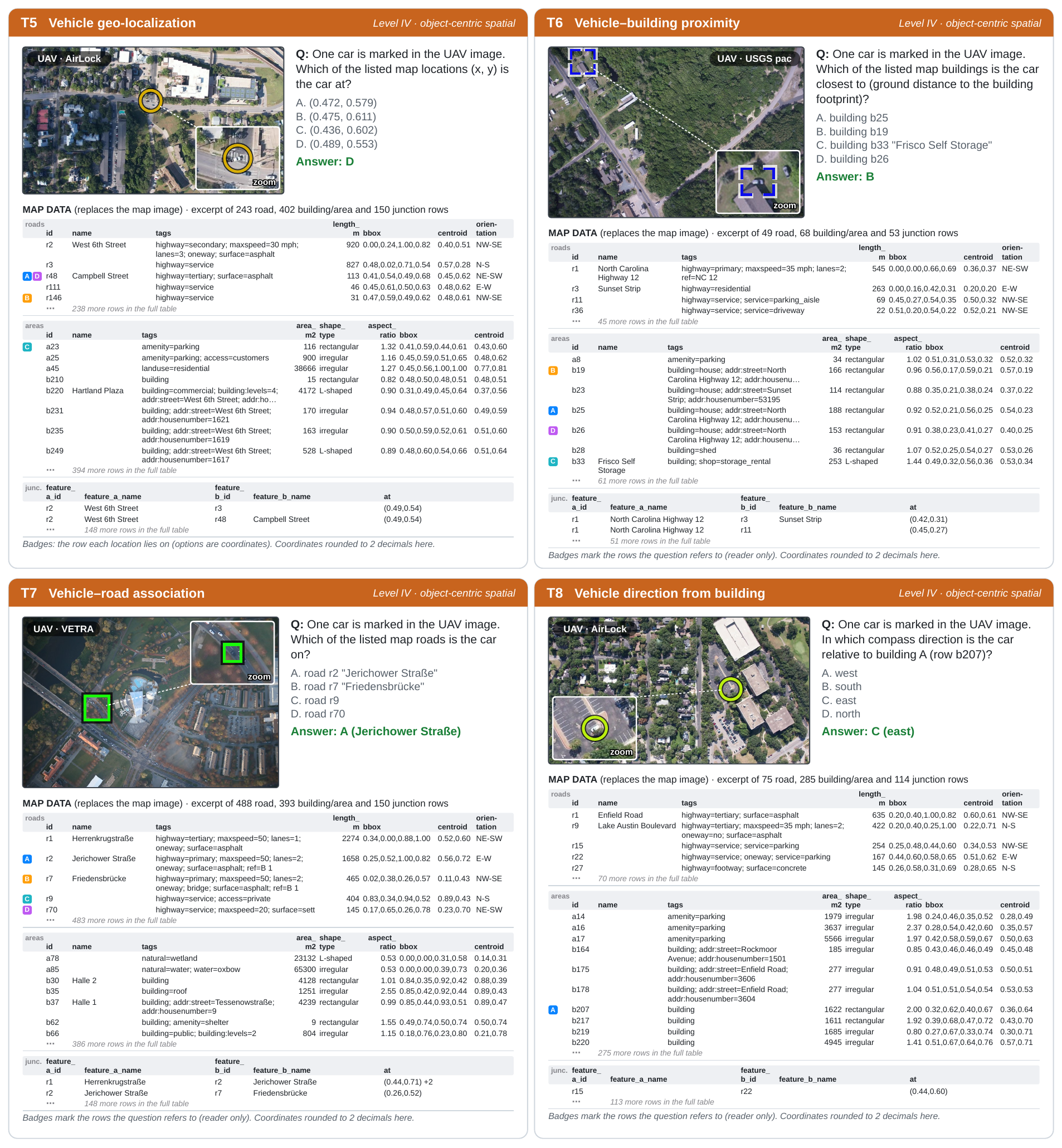}
  \caption{The questions of Figure~\ref{fig:task_examples_t5_t8} (T5--T8) in the Tabular version, laid out as in Figure~\ref{fig:task_examples_tabular_t1_t4}. Badges mark the rows the options refer to (T5: the row each candidate location lies on) and are for the reader only; the inset is a zoom on the marked car.}
  \label{fig:task_examples_tabular_t5_t8}
\end{figure}

Figures~\ref{fig:task_examples_tabular_t1_t4} and~\ref{fig:task_examples_tabular_t5_t8} show the eight questions of Figures~\ref{fig:task_examples_t1_t4} and~\ref{fig:task_examples_t5_t8} in the Tabular version. The UAV images, UAV-side visual prompts and answers are the same; the map image is replaced by the MAP DATA tables of the same window, and map-side visual prompts become row IDs or coordinates in the question and options.

\clearpage
\subsection{Level I: T1 \texorpdfstring{Map$\to$UAV}{Map-to-UAV} Instance Grounding}
\label{app:ex_t1}
One building is marked on the map; the model selects the corresponding instance among four buildings labelled in the UAV image.
In the Tabular version the marked building is named by its row ID.
All four options are distinct buildings verified in both views. We stratify the options by area and centrality ranks to limit geometric shortcuts (Table~\ref{tab:shortcut_heuristics}). Options are at least 34\,px apart on the map and at least 4.5\% of the image width apart in the UAV image.

\begin{mvcard}{T1\,\textperiodcentered\,Example 1}{AirLock · Austin, Texas, USA}{185\,m}{\texttt{T1\_0001}}
\mvimages{examples/T1_1}{0.2584}{0.4593}{0.2584}
\mvlabel{Visual} One building is marked on the map. Four buildings are marked and labelled A, B, C and D in the UAV image. \mvq{Question:} Which labelled building in the UAV image is the building marked on the map?
\par\mvlabel{Options} A.~Building A\quad B.~Building B\quad C.~Building C\quad D.~Building D\hfill\mvanswer{A}
\mvsep
\mvlabel{Tabular} MAP DATA replaces the map image (16 road/rail/water, 36 building/area and 14 junction rows; excerpt: 4 of 36 building/area rows). One building of the map is the target: the row with ID 383155354 in the Buildings / Areas table. Four buildings are marked and labelled A, B, C and D in the UAV image. \mvq{Question:} Which labelled building in the UAV image is the target map building?
\par\mvtable{@{}l@{\hspace{3pt}}lll>{\raggedright\arraybackslash}Xrlrll@{}}{& \textbf{id} & \textbf{name} & \textbf{category} & \textbf{tags} & \shortstack[r]{\textbf{area\_}\\\textbf{m2}} & \shortstack[l]{\textbf{shape\_}\\\textbf{type}} & \shortstack[r]{\textbf{aspect\_}\\\textbf{ratio}} & \textbf{bbox} & \textbf{centroid} \\}{\mvtag{mvInk}{target} & 383155354 &  & BUILDINGS & building; addr:street=Chictora Cove; addr:housenumber\ldots & 193 & irregular & 1.22 & 0.177,0.686,0.274,0.765 & 0.226,0.725 \\
 & 383155363 &  & BUILDINGS & building; addr:street=Chictora Cove; addr:housenumber\ldots & 283 & irregular & 0.82 & 0.059,0.690,0.161,0.814 & 0.110,0.753 \\
 & 383155351 &  & BUILDINGS & building; addr:street=Chictora Cove; addr:housenumber\ldots & 272 & irregular & 1.06 & 0.290,0.630,0.386,0.721 & 0.339,0.673 \\
 & 383155372 &  & BUILDINGS & building; addr:street=Chictora Cove; addr:housenumber\ldots & 141 & irregular & 0.55 & 0.000,0.618,0.067,0.740 & 0.022,0.680 \\}{}
\mvsep
\mvlabel{Debug} {\color{mvSub}Verified OSM footprints of the four UAV options, on the clean map (colour = letter). A is the building marked on the map. SAM3--OSM IoU of the pairs: A~0.69, B~0.89, C~0.81, D~0.56; answer area rank 2/4, centrality rank 4/4 (both stratified).}
\end{mvcard}

\begin{mvcard}{T1\,\textperiodcentered\,Example 2}{UAV-VisLoc · China}{646\,m}{\texttt{T1\_0023}}
\mvimages{examples/T1_2}{0.2789}{0.4183}{0.2789}
\mvlabel{Visual} One building is marked on the map. Four buildings are marked and labelled A, B, C and D in the UAV image. \mvq{Question:} Which labelled building in the UAV image is the building marked on the map?
\par\mvlabel{Options} A.~Building A\quad B.~Building B\quad C.~Building C\quad D.~Building D\hfill\mvanswer{B}
\mvsep
\mvlabel{Tabular} MAP DATA replaces the map image (8 road/rail/water, 22 building/area and 5 junction rows; excerpt: 4 of 22 building/area rows). One building of the map is the target: the row with ID 1231418151 in the Buildings / Areas table. Four buildings are marked and labelled A, B, C and D in the UAV image. \mvq{Question:} Which labelled building in the UAV image is the target map building?
\par\mvtable{@{}l@{\hspace{3pt}}lll>{\raggedright\arraybackslash}Xrlrll@{}}{& \textbf{id} & \textbf{name} & \textbf{category} & \textbf{tags} & \shortstack[r]{\textbf{area\_}\\\textbf{m2}} & \shortstack[l]{\textbf{shape\_}\\\textbf{type}} & \shortstack[r]{\textbf{aspect\_}\\\textbf{ratio}} & \textbf{bbox} & \textbf{centroid} \\}{\mvtag{mvInk}{target} & 1231418151 &  & BUILDINGS & building & 2885 & rectangular & 1.70 & 0.289,0.505,0.401,0.571 & 0.345,0.538 \\
 & 1231418152 &  & BUILDINGS & building & 2844 & rectangular & 1.79 & 0.286,0.426,0.400,0.489 & 0.343,0.457 \\
 & 1231418153 &  & BUILDINGS & building & 8602 & rectangular & 1.57 & 0.277,0.601,0.465,0.720 & 0.371,0.661 \\
 & 1231418150 &  & BUILDINGS & building & 2868 & rectangular & 1.77 & 0.416,0.505,0.527,0.568 & 0.471,0.537 \\}{}
\mvsep
\mvlabel{Debug} {\color{mvSub}Verified OSM footprints of the four UAV options, on the clean map (colour = letter). B is the building marked on the map. SAM3--OSM IoU of the pairs: A~0.92, B~0.93, C~0.93, D~0.82; answer area rank 2/4, centrality rank 2/4 (both stratified).}
\end{mvcard}

\clearpage
\subsection{Level I: T2 \texorpdfstring{UAV$\to$Map}{UAV-to-Map} Entity Grounding}
\label{app:ex_t2}
One building is marked in the UAV image; the model selects the corresponding map entity among four labelled map buildings.
In the Tabular version the options are four rows of the building table.
Distractor rules are as in T1 (Appendix~\ref{app:ex_t1}); no T2 question reuses a T1 query pair.

\begin{mvcard}{T2\,\textperiodcentered\,Example 1}{VETRA · Germany}{615\,m}{\texttt{T2\_0229}}
\mvimages{examples/T2_1}{0.2789}{0.4183}{0.2789}
\mvlabel{Visual} One building is marked in the UAV image. Four buildings are marked and labelled A, B, C and D on the map. \mvq{Question:} Which labelled building on the map is the building marked in the UAV image?
\par\mvlabel{Options} A.~Building A\quad B.~Building B\quad C.~Building C\quad D.~Building D\hfill\mvanswer{D}
\mvsep
\mvlabel{Tabular} MAP DATA replaces the map image (106 road/rail/water, 109 building/area and 136 junction rows; excerpt: 4 of 109 building/area rows). One building is marked in the UAV image. Four map buildings are listed as options A, B, C and D (rows of the Buildings / Areas table). \mvq{Question:} Which of the listed map buildings is the building marked in the UAV image?\par\mvlabel{Options} A.~building "Stadtbäcker Scharold" (ID: 536455330)\quad B.~building "McDonald's" (ID: 256301836)\quad C.~building "Hofner Hebetechnik GmbH" (ID: 242679234)\quad D.~building "Finstral Studio" (ID: 400512848)
\par\mvtable{@{}l@{\hspace{3pt}}l>{\raggedright\arraybackslash}p{0.13\linewidth}l>{\raggedright\arraybackslash}Xrlrll@{}}{& \textbf{id} & \textbf{name} & \textbf{category} & \textbf{tags} & \shortstack[r]{\textbf{area\_}\\\textbf{m2}} & \shortstack[l]{\textbf{shape\_}\\\textbf{type}} & \shortstack[r]{\textbf{aspect\_}\\\textbf{ratio}} & \textbf{bbox} & \textbf{centroid} \\}{\mvbadge{mvOptA}{A} & 536455330 & Stadtbäcker Scharold & BUILDINGS & building=commercial; shop=bakery; addr:\ldots & 1748 & irregular & 0.70 & 0.577,0.474,0.648,0.575 & 0.613,0.525 \\
\mvbadge{mvOptB}{B} & 256301836 & McDonald's & BUILDINGS & building; amenity=fast\_food; addr:stree\ldots & 606 & irregular & 0.57 & 0.673,0.267,0.710,0.333 & 0.691,0.300 \\
\mvbadge{mvOptC}{C} & 242679234 & Hofner Hebetechnik GmbH & BUILDINGS & building; addr:street=Winterbruckenweg\ldots & 1588 & rectangular & 0.52 & 0.320,0.157,0.384,0.280 & 0.352,0.219 \\
\mvbadge{mvOptD}{D} & 400512848 & Finstral Studio & BUILDINGS & building=industrial; addr:street=Winter\ldots & 1918 & irregular & 0.98 & 0.460,0.528,0.555,0.625 & 0.504,0.582 \\}{}
\mvsep
\mvlabel{Debug} {\color{mvSub}SAM3 masks of the buildings paired with the four map options, on the clean UAV image (colour = letter). D is the building marked in the UAV image. SAM3--OSM IoU of the pairs: A~0.92, B~0.93, C~0.92, D~0.91; answer area rank 4/4, centrality rank 1/4 (both stratified).}
\end{mvcard}

\begin{mvcard}{T2\,\textperiodcentered\,Example 2}{USGS · Gulf coast of Florida, USA}{506\,m}{\texttt{T2\_0157}}
\mvimages{examples/T2_2}{0.2790}{0.4180}{0.2790}
\mvlabel{Visual} One building is marked in the UAV image. Four buildings are marked and labelled A, B, C and D on the map. \mvq{Question:} Which labelled building on the map is the building marked in the UAV image?
\par\mvlabel{Options} A.~Building A\quad B.~Building B\quad C.~Building C\quad D.~Building D\hfill\mvanswer{A}
\mvsep
\mvlabel{Tabular} MAP DATA replaces the map image (98 road/rail/water, 80 building/area and 150 junction rows; excerpt: 4 of 80 building/area rows). One building is marked in the UAV image. Four map buildings are listed as options A, B, C and D (rows of the Buildings / Areas table). \mvq{Question:} Which of the listed map buildings is the building marked in the UAV image?\par\mvlabel{Options} A.~building (ID: 243116326)\quad B.~building "Surf Style" (ID: 523898194)\quad C.~building (ID: 243116347)\quad D.~building "Gulfview Hotel on the Beach" (ID: 192113277)
\par\mvtable{@{}l@{\hspace{3pt}}l>{\raggedright\arraybackslash}p{0.13\linewidth}l>{\raggedright\arraybackslash}Xrlrll@{}}{& \textbf{id} & \textbf{name} & \textbf{category} & \textbf{tags} & \shortstack[r]{\textbf{area\_}\\\textbf{m2}} & \shortstack[l]{\textbf{shape\_}\\\textbf{type}} & \shortstack[r]{\textbf{aspect\_}\\\textbf{ratio}} & \textbf{bbox} & \textbf{centroid} \\}{\mvbadge{mvOptA}{A} & 243116326 &  & BUILDINGS & building & 660 & irregular & 0.80 & 0.837,0.379,0.900,0.457 & 0.870,0.419 \\
\mvbadge{mvOptB}{B} & 523898194 & Surf Style & BUILDINGS & building; shop=clothes & 1309 & irregular & 0.84 & 0.694,0.343,0.777,0.441 & 0.736,0.392 \\
\mvbadge{mvOptC}{C} & 243116347 &  & BUILDINGS & building & 526 & irregular & 0.65 & 0.618,0.367,0.665,0.439 & 0.641,0.404 \\
\mvbadge{mvOptD}{D} & 192113277 & Gulfview Hotel on the Beach & BUILDINGS & building; tourism=hotel; addr:street=So\ldots & 791 & irregular & 0.79 & 0.444,0.466,0.504,0.541 & 0.473,0.502 \\}{}
\mvsep
\mvlabel{Debug} {\color{mvSub}SAM3 masks of the buildings paired with the four map options, on the clean UAV image (colour = letter). A is the building marked in the UAV image. SAM3--OSM IoU of the pairs: A~0.79, B~0.95, C~0.88, D~0.77; answer area rank 2/4, centrality rank 4/4 (both stratified).}
\end{mvcard}

\clearpage
\subsection{Level II: T3 Unmapped-Building Detection}
\label{app:ex_t3}
Four buildings are labelled in the UAV image; the OSM footprints of $k\in\{1,2,3\}$ of them (and 0--2 unmarked decoys) are deleted from the vector map, which is then re-rendered or re-serialized. The model selects all labelled buildings that are missing from the map.
Unmarked decoy deletions reduce empty-area cues. Each letter is positive in 50\% of questions (exact-set chance $1/14$).

\begin{mvcard}{T3\,\textperiodcentered\,Example 1}{AirLock · Austin, Texas, USA}{205\,m}{\texttt{T3\_0078}}
\mvimages{examples/T3_1}{0.2584}{0.4593}{0.2584}
\mvlabel{Visual} The map may be outdated: some buildings that exist in the UAV image may be missing from the map. Four buildings are marked and labelled A, B, C and D in the UAV image. \mvq{Question:} Which of the labelled buildings are NOT shown on the map (unmapped buildings)? One or more options can be correct.
\par\mvlabel{Options} A.~Building A\quad B.~Building B\quad C.~Building C\quad D.~Building D\hfill\mvanswer{A}
\mvsep
\mvlabel{Tabular} MAP DATA replaces the map image (18 road/rail/water, 78 building/area and 23 junction rows; excerpt: 3 of 78 building/area rows; red rows were deleted by the edit and are \emph{not} in the table). The map may be outdated: some buildings that exist in the UAV image may be missing from the map data. Four buildings are marked and labelled A, B, C and D in the UAV image. \mvq{Question:} Which of the labelled buildings are NOT in the map data (unmapped buildings)? One or more options can be correct.
\par\mvtable{@{}l@{\hspace{3pt}}lll>{\raggedright\arraybackslash}Xrlrll@{}}{& \textbf{id} & \textbf{name} & \textbf{category} & \textbf{tags} & \shortstack[r]{\textbf{area\_}\\\textbf{m2}} & \shortstack[l]{\textbf{shape\_}\\\textbf{type}} & \shortstack[r]{\textbf{aspect\_}\\\textbf{ratio}} & \textbf{bbox} & \textbf{centroid} \\}{\mvbadge{mvRed}{A} & \mvremoved{382602041} &  & \mvremoved{BUILDINGS} & \mvremoved{building; addr:street=Waterston Avenue; addr:housenum\ldots} & \mvremoved{124} & \mvremoved{irregular} & \mvremoved{0.82} & \mvremoved{0.383,0.547,0.449,0.628} & \mvremoved{0.414,0.585} \\
\mvbadge{mvGreen}{B} & 382395239 &  & BUILDINGS & building; addr:street=Waterston Avenue; addr:housenum\ldots & 173 & irregular & 0.88 & 0.569,0.421,0.649,0.511 & 0.610,0.465 \\
\mvbadge{mvGreen}{C} & 382395243 &  & BUILDINGS & building; addr:street=Waterston Avenue; addr:housenum\ldots & 256 & irregular & 0.97 & 0.481,0.355,0.594,0.471 & 0.536,0.413 \\
\mvbadge{mvGreen}{D} & 382395245 &  & BUILDINGS & building; addr:street=Palma Plaza; addr:housenumber=1\ldots & 199 & irregular & 0.99 & 0.602,0.186,0.700,0.285 & 0.649,0.236 \\}{}
\mvsep
\mvlabel{Debug} {\color{mvSub}Original map before the synthetic edit: the OSM footprints of A (red) were deleted and the map re-rendered with the same renderer; B, C and D (green) were kept. 2 unmarked decoy buildings (grey, hatched) were deleted as well, so an empty lot on the map is not by itself evidence for an option.}
\end{mvcard}

\begin{mvcard}{T3\,\textperiodcentered\,Example 2}{VETRA · Germany}{600\,m}{\texttt{T3\_0410}}
\mvimages{examples/T3_2}{0.2789}{0.4183}{0.2789}
\mvlabel{Visual} The map may be outdated: some buildings that exist in the UAV image may be missing from the map. Four buildings are marked and labelled A, B, C and D in the UAV image. \mvq{Question:} Which of the labelled buildings are NOT shown on the map (unmapped buildings)? One or more options can be correct.
\par\mvlabel{Options} A.~Building A\quad B.~Building B\quad C.~Building C\quad D.~Building D\hfill\mvanswer{C, D}
\mvsep
\mvlabel{Tabular} MAP DATA replaces the map image (134 road/rail/water, 87 building/area and 150 junction rows; excerpt: 2 of 87 building/area rows; red rows were deleted by the edit and are \emph{not} in the table). The map may be outdated: some buildings that exist in the UAV image may be missing from the map data. Four buildings are marked and labelled A, B, C and D in the UAV image. \mvq{Question:} Which of the labelled buildings are NOT in the map data (unmapped buildings)? One or more options can be correct.
\par\mvtable{@{}l@{\hspace{3pt}}l>{\raggedright\arraybackslash}p{0.13\linewidth}l>{\raggedright\arraybackslash}Xrlrll@{}}{& \textbf{id} & \textbf{name} & \textbf{category} & \textbf{tags} & \shortstack[r]{\textbf{area\_}\\\textbf{m2}} & \shortstack[l]{\textbf{shape\_}\\\textbf{type}} & \shortstack[r]{\textbf{aspect\_}\\\textbf{ratio}} & \textbf{bbox} & \textbf{centroid} \\}{\mvbadge{mvGreen}{A} & 93133975 &  & BUILDINGS & building; addr:street=Daimlerstraße; ad\ldots & 1570 & irregular & 0.50 & 0.432,0.137,0.488,0.249 & 0.460,0.194 \\
\mvbadge{mvGreen}{B} & 93133978 &  & BUILDINGS & building; addr:street=Welserstraße; add\ldots & 2295 & irregular & 2.28 & 0.473,0.338,0.617,0.401 & 0.544,0.371 \\
\mvbadge{mvRed}{C} & \mvremoved{93133987} &  & \mvremoved{BUILDINGS} & \mvremoved{building=warehouse; addr:street=Welsers\ldots} & \mvremoved{3458} & \mvremoved{irregular} & \mvremoved{2.27} & \mvremoved{0.443,0.244,0.625,0.324} & \mvremoved{0.534,0.283} \\
\mvbadge{mvRed}{D} & \mvremoved{242107128} & \mvremoved{Schlosserei Bickebach} & \mvremoved{BUILDINGS} & \mvremoved{building=industrial; addr:street=Wernhe\ldots} & \mvremoved{921} & \mvremoved{rectangular} & \mvremoved{0.73} & \mvremoved{0.589,0.812,0.651,0.895} & \mvremoved{0.620,0.853} \\}{}
\mvsep
\mvlabel{Debug} {\color{mvSub}Original map before the synthetic edit: the OSM footprints of C and D (red) were deleted and the map re-rendered with the same renderer; A and B (green) were kept. No decoy building was deleted in this question (0--2 per question).}
\end{mvcard}

\clearpage
\subsection{Level III: T4 UAV Heading Estimation}
\label{app:ex_t4}
Given the plain map (or its table) and the plain UAV image, the model selects the compass direction that the top edge of the UAV image faces. The options are always four directions 90$^\circ$ apart.
The homography gives the heading at the image centre. We exclude oblique frames, heading spread above $10^\circ$, and headings more than $20^\circ$ from the nearest of eight compass directions. The closest distractor is then at least $70^\circ$ from the measured heading. We sample round-robin across the eight heading groups. Choosing the direction closest to north scores 24.2\%.

\begin{mvcard}{T4\,\textperiodcentered\,Example 1}{USGS · Gulf coast of Florida, USA}{525\,m}{\texttt{T4\_0401}}
\mvimages{examples/T4_1}{0.2790}{0.4180}{0.2790}
\mvlabel{Visual} \mvq{Question:} Which compass direction does the top edge of the UAV image face? (i.e., moving from the bottom of the UAV image towards its top, which direction on the map are you heading?)
\par\mvlabel{Options} A.~north-east\quad B.~south-east\quad C.~north-west\quad D.~south-west\hfill\mvanswer{C (north-west)}
\mvsep
\mvlabel{Tabular} MAP DATA replaces the map image (42 road/rail/water, 345 building/area and 57 junction rows; excerpt: 4 of 42 road/rail/water rows). \emph{(question text as in the Visual version)}
\par\mvtable{@{}l@{\hspace{3pt}}>{\raggedright\arraybackslash}p{0.115\linewidth}>{\raggedright\arraybackslash}p{0.15\linewidth}l>{\raggedright\arraybackslash}Xrlll@{}}{& \textbf{id} & \textbf{name} & \textbf{category} & \textbf{tags} & \shortstack[r]{\textbf{length\_}\\\textbf{m}} & \textbf{bbox} & \textbf{centroid} & \shortstack[l]{\textbf{orien-}\\\textbf{tation}} \\}{ & 11317309,\allowbreak\,\ldots & Excelsior & ROADS & highway=residential; access=destinati\ldots & 979 & 0.275,0.289,0.994,0.954 & 0.670,0.571 & NE-SW \\
 & 48181200 & Midnight Pass Road & ROADS & highway=secondary; maxspeed=35 mph; l\ldots & 582 & 0.190,-0.000,0.660,1.000 & 0.458,0.528 & NW-SE \\
 & 769577335,\allowbreak\,\ldots & Casa Blanca Street & ROADS & highway=residential; oneway; access=d\ldots & 412 & -0.000,0.167,0.329,0.491 & 0.221,0.274 & NE-SW \\
 & 11320299,\allowbreak\,\ldots & Bay Oaks & ROADS & highway=residential; access=destinati\ldots & 398 & 0.282,-0.000,0.647,0.212 & 0.411,0.131 & E-W \\}{}
\mvsep
\mvlabel{Debug} {\color{mvSub}The UAV image heading is approximately 314\textdegree{} (north-west). The options (compass rose) are 90\textdegree{} apart. Heading spread across the frame is 1.9\textdegree{}, with a registration error of 0.7\,m.}
\end{mvcard}

\begin{mvcard}{T4\,\textperiodcentered\,Example 2}{UAV-VisLoc · China}{911\,m}{\texttt{T4\_0204}}
\mvimages{examples/T4_2}{0.2789}{0.4183}{0.2789}
\mvlabel{Visual} \mvq{Question:} Which compass direction does the top edge of the UAV image face? (i.e., moving from the bottom of the UAV image towards its top, which direction on the map are you heading?)
\par\mvlabel{Options} A.~west\quad B.~north\quad C.~south\quad D.~east\hfill\mvanswer{A (west)}
\mvsep
\mvlabel{Tabular} MAP DATA replaces the map image (27 road/rail/water, 10 building/area and 34 junction rows; excerpt: 2 of 27 road/rail/water rows). \emph{(question text as in the Visual version)}
\par\mvtable{@{}l@{\hspace{3pt}}>{\raggedright\arraybackslash}p{0.115\linewidth}>{\raggedright\arraybackslash}p{0.15\linewidth}l>{\raggedright\arraybackslash}Xrlll@{}}{& \textbf{id} & \textbf{name} & \textbf{category} & \textbf{tags} & \shortstack[r]{\textbf{length\_}\\\textbf{m}} & \textbf{bbox} & \textbf{centroid} & \shortstack[l]{\textbf{orien-}\\\textbf{tation}} \\}{ & 1107935612,\allowbreak\,\ldots & \mvcjk{0.72em}{examples/_cjk/502dafa58c.pdf} & ROADS & highway=motorway; lanes=2; oneway; re\ldots & 1403 & 0.367,-0.000,1.000,0.459 & 0.622,0.178 & NW-SE \\
 & 37096900 & \mvcjk{0.72em}{examples/_cjk/17cda9d9d5.pdf} - \mvcjk{0.72em}{examples/_cjk/a68943cfb3.pdf} & ROADS & highway=trunk; ref=G307 & 962 & 0.092,0.605,1.000,1.000 & 0.475,0.886 & E-W \\}{}
\mvsep
\mvlabel{Debug} {\color{mvSub}The top edge of the UAV image faces 270\textdegree{}, 0\textdegree{} from west; the options (compass rose) are 90\textdegree{} apart. Heading spread across the frame 0.4\textdegree{}; registration error 1.1\,m.}
\end{mvcard}

\clearpage
\subsection{Level IV: T5 Vehicle Geo-Localization}
\label{app:ex_t5}
A vehicle is marked in the UAV image and four locations are marked on the map; the model selects the vehicle's position. In the Tabular version the locations are given as coordinates in the frame of the tables.
Vehicles (here and in T6--T8) are SAM3 detections kept only if car-like in ground-projected size (5--16\,m$^2$) with confidence at least 0.5. Distractor locations lie on drivable roads or parking areas, at least $\max(20\,\text{m}, 5\times$ registration error$)$ from the answer and from each other, so road semantics alone cannot identify the answer.

\begin{mvcard}{T5\,\textperiodcentered\,Example 1}{AirLock · Austin, Texas, USA}{431\,m}{\texttt{T5\_ex1}}
\mvimages{examples/T5_1}{0.2584}{0.4593}{0.2584}
\mvlabel{Visual} One car is marked in the UAV image. Four locations are marked and labelled A, B, C and D on the map. \mvq{Question:} Which labelled location on the map is the marked car at?
\par\mvlabel{Options} A.~Location A\quad B.~Location B\quad C.~Location C\quad D.~Location D\hfill\mvanswer{C}
\mvsep
\mvlabel{Tabular} MAP DATA replaces the map image (76 road/rail/water, 287 building/area and 102 junction rows; excerpt: 2 of 76 road/rail/water rows). One car is marked in the UAV image. Four map locations are listed as options A, B, C and D (x, y in the frame of the map tables). \mvq{Question:} Which of the listed map locations is the marked car at?\par\mvlabel{Options} A.~location (x, y) = (0.409, 0.606)\quad B.~location (x, y) = (0.491, 0.493)\quad C.~location (x, y) = (0.439, 0.556)\quad D.~location (x, y) = (0.495, 0.377)
\par\mvtable{@{}l@{\hspace{3pt}}>{\raggedright\arraybackslash}p{0.115\linewidth}>{\raggedright\arraybackslash}p{0.15\linewidth}l>{\raggedright\arraybackslash}Xrlll@{}}{& \textbf{id} & \textbf{name} & \textbf{category} & \textbf{tags} & \shortstack[r]{\textbf{length\_}\\\textbf{m}} & \textbf{bbox} & \textbf{centroid} & \shortstack[l]{\textbf{orien-}\\\textbf{tation}} \\}{\mvbadge{mvOptA}{A}\mvbadge{mvOptB}{B}\mvbadge{mvOptC}{C} & 160839711,\allowbreak\,\ldots & Charlotte Street & ROADS & highway=residential; surface=asphalt & 176 & 0.408,0.176,0.656,0.609 & 0.503,0.441 & NE-SW \\
\mvbadge{mvOptD}{D} & 15410415,\allowbreak\,\ldots & West 11th Street & ROADS & highway=residential; maxspeed=25 mph\ldots & 360 & -0.000,0.099,0.879,0.734 & 0.549,0.468 & NW-SE \\}{}
\mvsep
\mvlabel{Debug} {\color{mvSub}Marked car lifted onto the map through the registration (\mvstar), at option C; the badges give the distance of each distractor from the car. Distractors lie on drivable roads and parking areas, at least 20\,m apart; A and B lie on the car's road (Charlotte Street). Registration error 1.7\,m.}
\end{mvcard}

\begin{mvcard}{T5\,\textperiodcentered\,Example 2}{VETRA · Germany}{503\,m}{\texttt{T5\_ex2}}
\mvimages{examples/T5_2}{0.2789}{0.4183}{0.2789}
\mvlabel{Visual} One car is marked in the UAV image. Four locations are marked and labelled A, B, C and D on the map. \mvq{Question:} Which labelled location on the map is the marked car at?
\par\mvlabel{Options} A.~Location A\quad B.~Location B\quad C.~Location C\quad D.~Location D\hfill\mvanswer{A}
\mvsep
\mvlabel{Tabular} MAP DATA replaces the map image (424 road/rail/water, 354 building/area and 150 junction rows; excerpt: 2 of 424 road/rail/water rows). One car is marked in the UAV image. Four map locations are listed as options A, B, C and D (x, y in the frame of the map tables). \mvq{Question:} Which of the listed map locations is the marked car at?\par\mvlabel{Options} A.~location (x, y) = (0.452, 0.505)\quad B.~location (x, y) = (0.516, 0.624)\quad C.~location (x, y) = (0.342, 0.637)\quad D.~location (x, y) = (0.496, 0.567)
\par\mvtable{@{}l@{\hspace{3pt}}>{\raggedright\arraybackslash}p{0.115\linewidth}>{\raggedright\arraybackslash}p{0.15\linewidth}l>{\raggedright\arraybackslash}Xrlll@{}}{& \textbf{id} & \textbf{name} & \textbf{category} & \textbf{tags} & \shortstack[r]{\textbf{length\_}\\\textbf{m}} & \textbf{bbox} & \textbf{centroid} & \shortstack[l]{\textbf{orien-}\\\textbf{tation}} \\}{\mvbadge{mvOptA}{A}\mvbadge{mvOptB}{B}\mvbadge{mvOptD}{D} & 100307487,\allowbreak\,\ldots & Tegernseer Landstraße & ROADS & highway=trunk; maxspeed=60; lanes=2\ldots & 1889 & 0.163,-0.000,0.733,1.000 & 0.437,0.461 & NW-SE \\
\mvbadge{mvOptC}{C} & 4981748 & Zasingerstraße & ROADS & highway=residential; maxspeed=30; sur\ldots & 136 & 0.224,0.557,0.434,0.724 & 0.342,0.643 & NW-SE \\}{}
\mvsep
\mvlabel{Debug} {\color{mvSub}Marked car lifted onto the map through the registration (\mvstar), at option A; the badges give the distance of each distractor from the car. Distractors lie on drivable roads and parking areas, at least 20\,m apart; B and D lie on the car's road (Tegernseer Landstraße). Registration error 1.4\,m.}
\end{mvcard}

\clearpage
\subsection{Level IV: T6 Vehicle--Building Proximity}
\label{app:ex_t6}
A vehicle is marked in the UAV image; the model selects, among four labelled map buildings, the one nearest to the vehicle (ground distance to the footprint).
The answer is the nearest of \emph{all} OSM buildings, not only the options, closer than the runner-up by at least $\max(4\,\text{m}, 3\times$ error$)$ and by a factor of 1.5, and agrees with the nearest instance mask in the UAV image; area and centrality ranks are stratified as in T1.

\begin{mvcard}{T6\,\textperiodcentered\,Example 1}{USGS · Gulf coast of Florida, USA}{541\,m}{\texttt{T1\_0445}}
\mvimages{examples/T6_1}{0.2790}{0.4180}{0.2790}
\mvlabel{Visual} One car is marked in the UAV image. Four buildings are labelled A, B, C and D on the map. \mvq{Question:} Which labelled building on the map is the marked car closest to (ground distance to the building footprint)?
\par\mvlabel{Options} A.~Building A\quad B.~Building B\quad C.~Building C\quad D.~Building D\hfill\mvanswer{C}
\mvsep
\mvlabel{Tabular} MAP DATA replaces the map image (29 road/rail/water, 95 building/area and 30 junction rows; excerpt: 4 of 95 building/area rows). One car is marked in the UAV image. Four map buildings are listed as options A, B, C and D (rows of the Buildings / Areas table). \mvq{Question:} Which of the listed map buildings is the marked car closest to (ground distance to the building footprint)?\par\mvlabel{Options} A.~building (ID: 523216887)\quad B.~building (ID: 523211996)\quad C.~building (ID: 523211974)\quad D.~building (ID: 523212000)
\par\mvtable{@{}l@{\hspace{3pt}}lll>{\raggedright\arraybackslash}Xrlrll@{}}{& \textbf{id} & \textbf{name} & \textbf{category} & \textbf{tags} & \shortstack[r]{\textbf{area\_}\\\textbf{m2}} & \shortstack[l]{\textbf{shape\_}\\\textbf{type}} & \shortstack[r]{\textbf{aspect\_}\\\textbf{ratio}} & \textbf{bbox} & \textbf{centroid} \\}{\mvbadge{mvOptA}{A} & 523216887 &  & BUILDINGS & building; addr:street=Captains Place; addr:housenumbe\ldots & 801 & irregular & 0.61 & 0.355,0.498,0.407,0.585 & 0.377,0.540 \\
\mvbadge{mvOptB}{B} & 523211996 &  & BUILDINGS & building; addr:street=Half Moon Walk; addr:housenumbe\ldots & 497 & irregular & 0.99 & 0.414,0.355,0.462,0.403 & 0.438,0.377 \\
\mvbadge{mvOptC}{C} & 523211974 &  & BUILDINGS & building; addr:street=Gordon Drive; addr:housenumber=\ldots & 1454 & irregular & 0.67 & 0.230,0.383,0.296,0.482 & 0.268,0.429 \\
\mvbadge{mvOptD}{D} & 523212000 &  & BUILDINGS & building=house; addr:street=Half Moon Walk; addr:hous\ldots & 517 & irregular & 1.16 & 0.661,0.350,0.726,0.407 & 0.692,0.378 \\}{}
\mvsep
\mvlabel{Debug} {\color{mvSub}Lifted car (\mvstar) with its ground distance to each footprint (badges). C is the nearest of all OSM buildings, 47\,m closer than the runner-up (registration error 1.4\,m), and also the nearest SAM3 mask in the UAV image.}
\end{mvcard}

\begin{mvcard}{T6\,\textperiodcentered\,Example 2}{AirLock · Austin, Texas, USA}{708\,m}{\texttt{T1\_0024}}
\mvimages{examples/T6_2}{0.2584}{0.4593}{0.2584}
\mvlabel{Visual} One car is marked in the UAV image. Four buildings are labelled A, B, C and D on the map. \mvq{Question:} Which labelled building on the map is the marked car closest to (ground distance to the building footprint)?
\par\mvlabel{Options} A.~Building A\quad B.~Building B\quad C.~Building C\quad D.~Building D\hfill\mvanswer{D}
\mvsep
\mvlabel{Tabular} MAP DATA replaces the map image (797 road/rail/water, 559 building/area and 150 junction rows; excerpt: 4 of 559 building/area rows). One car is marked in the UAV image. Four map buildings are listed as options A, B, C and D (rows of the Buildings / Areas table). \mvq{Question:} Which of the listed map buildings is the marked car closest to (ground distance to the building footprint)?\par\mvlabel{Options} A.~building (ID: 99868630)\quad B.~building "Seaholm Residences" (ID: 516271460)\quad C.~building (ID: 99868617)\quad D.~building (ID: 135049606)
\par\mvtable{@{}l@{\hspace{3pt}}l>{\raggedright\arraybackslash}p{0.13\linewidth}l>{\raggedright\arraybackslash}Xrlrll@{}}{& \textbf{id} & \textbf{name} & \textbf{category} & \textbf{tags} & \shortstack[r]{\textbf{area\_}\\\textbf{m2}} & \shortstack[l]{\textbf{shape\_}\\\textbf{type}} & \shortstack[r]{\textbf{aspect\_}\\\textbf{ratio}} & \textbf{bbox} & \textbf{centroid} \\}{\mvbadge{mvOptA}{A} & 99868630 &  & BUILDINGS & building=office; building:levels=1 & 1373 & irregular & 1.08 & 0.683,0.253,0.754,0.318 & 0.717,0.285 \\
\mvbadge{mvOptB}{B} & 516271460 & Seaholm Residences & BUILDINGS & building; building:levels=29; addr:stre\ldots & 2772 & irregular & 0.74 & 0.367,0.395,0.451,0.509 & 0.409,0.452 \\
\mvbadge{mvOptC}{C} & 99868617 &  & BUILDINGS & building=apartments; addr:street=West A\ldots & 1211 & irregular & 0.60 & 0.442,0.275,0.495,0.363 & 0.468,0.317 \\
\mvbadge{mvOptD}{D} & 135049606 &  & BUILDINGS & building; amenity=parking; access=priva\ldots & 3623 & rectangular & 1.12 & 0.430,0.116,0.537,0.213 & 0.482,0.165 \\}{}
\mvsep
\mvlabel{Debug} {\color{mvSub}Lifted car (\mvstar) with its ground distance to each footprint (badges). D is the nearest of all OSM buildings, 38\,m closer than the runner-up (registration error 1.6\,m), and also the nearest SAM3 mask in the UAV image.}
\end{mvcard}

\clearpage
\subsection{Level IV: T7 Vehicle--Road Association}
\label{app:ex_t7}
A vehicle is marked in the UAV image; the model selects, among four highlighted map roads, the road the vehicle is on.
{The vehicle lies on the carriageway, aligned within $25^\circ$ of the road and at least 30\,m from other roads outside junctions. We stratify road options by width, length, and class (Table~\ref{tab:qa_tasks}). Selecting the widest road yields 25.2\% accuracy.}

\begin{mvcard}{T7\,\textperiodcentered\,Example 1}{VETRA · Germany}{504\,m}{\texttt{T2\_0019}}
\mvimages{examples/T7_1}{0.2789}{0.4183}{0.2789}
\mvlabel{Visual} One car is marked in the UAV image. Four roads are highlighted and labelled A, B, C and D on the map. \mvq{Question:} Which labelled road on the map is the marked car on?
\par\mvlabel{Options} A.~Road A\quad B.~Road B\quad C.~Road C\quad D.~Road D\hfill\mvanswer{B (Sankt-Blasien-Straße)}
\mvsep
\mvlabel{Tabular} MAP DATA replaces the map image (193 road/rail/water, 263 building/area and 150 junction rows; excerpt: 4 of 193 road/rail/water rows). One car is marked in the UAV image. Four map roads are listed as options A, B, C and D (rows of the Roads / Railways / Waterways table). \mvq{Question:} Which of the listed map roads is the marked car on?\par\mvlabel{Options} A.~road "Georg-Brauchle-Ring" (ID: 4300524,4300523,95800607,146396400)\quad B.~road "Sankt-Blasien-Straße" (ID: 23540976)\quad C.~road "Spiridon-Louis-Ring" (ID: 1143276742,1279888068,17919189,17919030)\quad D.~road "Birnauer Straße" (ID: 311413661,89360845)
\par\mvtable{@{}l@{\hspace{3pt}}>{\raggedright\arraybackslash}p{0.115\linewidth}>{\raggedright\arraybackslash}p{0.15\linewidth}l>{\raggedright\arraybackslash}Xrlll@{}}{& \textbf{id} & \textbf{name} & \textbf{category} & \textbf{tags} & \shortstack[r]{\textbf{length\_}\\\textbf{m}} & \textbf{bbox} & \textbf{centroid} & \shortstack[l]{\textbf{orien-}\\\textbf{tation}} \\}{\mvbadge{mvOptA}{A} & 4300524,\allowbreak\,\ldots & Georg-Brauchle-Ring & ROADS & highway=trunk; maxspeed=60; lanes=2\ldots & 287 & -0.000,0.292,0.290,0.315 & 0.139,0.303 & E-W \\
\mvbadge{mvOptB}{B} & 23540976 & Sankt-Blasien-Straße & ROADS & highway=residential & 218 & 0.473,0.377,0.849,0.515 & 0.709,0.450 & E-W \\
\mvbadge{mvOptC}{C} & 1143276742,\allowbreak\,\ldots & Spiridon-Louis-Ring & ROADS & highway=unclassified; maxspeed=30; la\ldots & 312 & -0.000,0.379,0.394,0.658 & 0.265,0.538 & NW-SE \\
\mvbadge{mvOptD}{D} & 311413661,\allowbreak\,\ldots & Birnauer Straße & ROADS & highway=residential; maxspeed=30; sur\ldots & 284 & 0.480,0.504,1.000,0.721 & 0.697,0.632 & NE-SW \\}{}
\mvsep
\mvlabel{Debug} {\color{mvSub}Lifted car (\mvstar) on road B (Sankt-Blasien-Straße, residential); the badges give the distances to the other option roads. The car is on the carriageway, aligned with the road and on the SAM3 road mask, and every other drivable road is at least 30\,m away (11 drivable roads visible).}
\end{mvcard}

\begin{mvcard}{T7\,\textperiodcentered\,Example 2}{AirLock · Austin, Texas, USA}{588\,m}{\texttt{T2\_0034}}
\mvimages{examples/T7_2}{0.2584}{0.4593}{0.2584}
\mvlabel{Visual} One car is marked in the UAV image. Four roads are highlighted and labelled A, B, C and D on the map. \mvq{Question:} Which labelled road on the map is the marked car on?
\par\mvlabel{Options} A.~Road A\quad B.~Road B\quad C.~Road C\quad D.~Road D\hfill\mvanswer{A (Speedway)}
\mvsep
\mvlabel{Tabular} MAP DATA replaces the map image (440 road/rail/water, 204 building/area and 150 junction rows; excerpt: 4 of 440 road/rail/water rows). One car is marked in the UAV image. Four map roads are listed as options A, B, C and D (rows of the Roads / Railways / Waterways table). \mvq{Question:} Which of the listed map roads is the marked car on?\par\mvlabel{Options} A.~road "Speedway" (ID: 25703280,124953127,571500826,124953126,37749597,37749598,939765764)\quad B.~road "Duval Street" (ID: 126015162,126015163,655283373,126015164)\quad C.~road "Wichita Street" (ID: 25775203)\quad D.~road "East 27th Street" (ID: 328089344,15385824)
\par\mvtable{@{}l@{\hspace{3pt}}>{\raggedright\arraybackslash}p{0.115\linewidth}>{\raggedright\arraybackslash}p{0.15\linewidth}l>{\raggedright\arraybackslash}Xrlll@{}}{& \textbf{id} & \textbf{name} & \textbf{category} & \textbf{tags} & \shortstack[r]{\textbf{length\_}\\\textbf{m}} & \textbf{bbox} & \textbf{centroid} & \shortstack[l]{\textbf{orien-}\\\textbf{tation}} \\}{\mvbadge{mvOptA}{A} & 25703280,\allowbreak\,\ldots & Speedway & ROADS & highway=tertiary; surface=asphalt & 569 & 0.401,0.000,0.610,0.991 & 0.476,0.310 & N-S \\
\mvbadge{mvOptB}{B} & 126015162,\allowbreak\,\ldots & Duval Street & ROADS & highway=tertiary; maxspeed=30 mph; la\ldots & 362 & 0.755,0.044,1.000,0.484 & 0.825,0.368 & NE-SW \\
\mvbadge{mvOptC}{C} & 25775203 & Wichita Street & ROADS & highway=unclassified; oneway; surface\ldots & 243 & 0.226,0.343,0.262,0.754 & 0.247,0.519 & N-S \\
\mvbadge{mvOptD}{D} & 328089344,\allowbreak\,\ldots & East 27th Street & ROADS & highway=unclassified; surface=asphalt & 114 & 0.262,0.343,0.454,0.360 & 0.362,0.352 & E-W \\}{}
\mvsep
\mvlabel{Debug} {\color{mvSub}Lifted car (\mvstar) on road A (Speedway, tertiary); the badges give the distances to the other option roads. The car is on the carriageway, aligned with the road and on the SAM3 road mask, and every other drivable road is at least 30\,m away (14 drivable roads visible).}
\end{mvcard}

\clearpage
\subsection{Level IV: T8 Vehicle Direction from Building}
\label{app:ex_t8}
A vehicle is marked in the UAV image and one building is labelled A on the map; the model answers in which compass direction the vehicle lies relative to building A.
T8 combines cross-view building grounding and heading with bearing estimation. The vehicle is 3--40\,m from A, and its bearing is at least $22.5^\circ$ from any sector boundary after accounting for error. Treating the UAV image as north-up gives the wrong answer in about three quarters of cases.

\begin{mvcard}{T8\,\textperiodcentered\,Example 1}{UAV-VisLoc · China}{483\,m}{\texttt{T3\_0094}}
\mvimages{examples/T8_1}{0.2789}{0.4183}{0.2789}
\mvlabel{Visual} One car is marked in the UAV image. One building is labelled "A" on the map. \mvq{Question:} In which compass direction is the marked car located relative to building A?
\par\mvlabel{Options} A.~west\quad B.~north\quad C.~south\quad D.~east\hfill\mvanswer{A (west)}
\mvsep
\mvlabel{Tabular} MAP DATA replaces the map image (24 road/rail/water, 74 building/area and 40 junction rows; excerpt: 3 of 74 building/area rows). One car is marked in the UAV image. Building A is the row with ID 721133900 in the Buildings / Areas table. \mvq{Question:} In which compass direction is the marked car located relative to building A?
\par\mvtable{@{}l@{\hspace{3pt}}lll>{\raggedright\arraybackslash}Xrlrll@{}}{& \textbf{id} & \textbf{name} & \textbf{category} & \textbf{tags} & \shortstack[r]{\textbf{area\_}\\\textbf{m2}} & \shortstack[l]{\textbf{shape\_}\\\textbf{type}} & \shortstack[r]{\textbf{aspect\_}\\\textbf{ratio}} & \textbf{bbox} & \textbf{centroid} \\}{\mvbadge{mvOptA}{A} & 721133900 &  & BUILDINGS & building & 638 & rectangular & 0.73 & 0.652,0.358,0.708,0.436 & 0.680,0.397 \\
 & 721133902 &  & BUILDINGS & building & 927 & irregular & 1.28 & 0.625,0.434,0.715,0.504 & 0.674,0.470 \\
 & 721133896 &  & BUILDINGS & building & 487 & rectangular & 0.50 & 0.648,0.277,0.691,0.363 & 0.669,0.320 \\}{}
\mvsep
\mvlabel{Debug} {\color{mvSub}Compass sectors ($\pm$45\textdegree) around the centroid of building A: the car (\mvstar) is at bearing 286\textdegree{}, 17\,m from A, i.e.\ west. The top edge of the UAV image faces 169\textdegree{}, so reading the UAV image as if it were north-up would give ``east''.}
\end{mvcard}

\begin{mvcard}{T8\,\textperiodcentered\,Example 2}{AirLock · Austin, Texas, USA}{431\,m}{\texttt{T3\_0062}}
\mvimages{examples/T8_2}{0.2584}{0.4593}{0.2584}
\mvlabel{Visual} One car is marked in the UAV image. One building is labelled "A" on the map. \mvq{Question:} In which compass direction is the marked car located relative to building A?
\par\mvlabel{Options} A.~west\quad B.~east\quad C.~south\quad D.~north\hfill\mvanswer{C (south)}
\mvsep
\mvlabel{Tabular} MAP DATA replaces the map image (148 road/rail/water, 194 building/area and 150 junction rows; excerpt: 3 of 194 building/area rows). One car is marked in the UAV image. Building A is the row with ID 382559228 in the Buildings / Areas table. \mvq{Question:} In which compass direction is the marked car located relative to building A?
\par\mvtable{@{}l@{\hspace{3pt}}lll>{\raggedright\arraybackslash}Xrlrll@{}}{& \textbf{id} & \textbf{name} & \textbf{category} & \textbf{tags} & \shortstack[r]{\textbf{area\_}\\\textbf{m2}} & \shortstack[l]{\textbf{shape\_}\\\textbf{type}} & \shortstack[r]{\textbf{aspect\_}\\\textbf{ratio}} & \textbf{bbox} & \textbf{centroid} \\}{\mvbadge{mvOptA}{A} & 382559228 &  & BUILDINGS & building; addr:street=West 6th Street; addr:housenumb\ldots & 1557 & irregular & 0.76 & 0.334,0.374,0.460,0.538 & 0.399,0.456 \\
 & 382559661 &  & BUILDINGS & building & 57 & irregular & 0.89 & 0.341,0.419,0.363,0.444 & 0.351,0.432 \\
 & 382559480 &  & BUILDINGS & building & 17 & rectangular & 1.20 & 0.360,0.397,0.374,0.409 & 0.367,0.403 \\}{}
\mvsep
\mvlabel{Debug} {\color{mvSub}Compass sectors ($\pm$45\textdegree) around the centroid of building A: the car (\mvstar) is at bearing 198\textdegree{}, 15\,m from A, i.e.\ south. The top edge of the UAV image faces 74\textdegree{}, so reading the UAV image as if it were north-up would give ``east''.}
\end{mvcard}

\flushbottom

\clearpage
\section{Evaluation Protocol}
\label{appendix:eval_protocol}

\subsection{Metric and Scoring}
All tasks are evaluated using \emph{multiple-choice accuracy}:
\begin{equation}
\text{Accuracy} = \frac{1}{N} \sum_{i=1}^{N} \mathbb{I}[\text{pred}_i = \text{label}_i]
\end{equation}
where $\text{pred}_i$ is the predicted option letter(s) and $\text{label}_i$ is the ground truth.
Tasks require either \textbf{single-answer} selection (one letter) or \textbf{multi-answer} selection: T3 (unmapped-building detection) asks for all labelled buildings that are missing from the map and is the only multi-answer task; all other tasks have exactly one correct option.

A prediction is correct if it equals the ground-truth letter, or for T3 the exact ground-truth set. Overall accuracy is the mean of the eight task accuracies. Invalid predictions, refusals, truncated responses, and over-length prompts count as incorrect. Requests failing with rate-limit, server, or timeout errors, or an empty message, are retried with exponential backoff up to five times. Every response is logged with question ID, model, provider, finish reason, and token usage, so all scores can be recomputed from these logs without re-querying the models. Prompts are versioned in \texttt{prompts\_config.json}, and evaluation uses stratified sampling with a fixed seed (42) to select $n$ questions per task from each source. We will release the scripts and configurations.

\subsection{Request Construction}
The shared heads, task-specific text, and answer-option format of all eight templates are given in Appendix~\ref{app:task_examples}, instantiated for two examples per task. Each question is a single user turn with no system prompt or in-context examples: the Visual version contains the map (Image~1), the UAV image (Image~2), and the prompt text; the Tabular version contains the UAV image and the prompt text, including the MAP DATA tables (Appendix~\ref{app:task_examples}). Both images are resized to 640\,px on the longest side, preserving aspect ratio, and sent as base64 data. The prompt text is the dataset record's question with its last line replaced by a zero-shot chain-of-thought instruction~\citep{kojima2022zeroshot}: ``\texttt{Think step by step, then end with Answer: <letter>.}'' for single-answer tasks, and the analogous multi-letter instruction for T3. Figure~\ref{fig:eval_prompt_example} shows a complete request. For the heading-aligned maps of Section~\ref{sec:exp_improve}, the north-up sentence is replaced by one stating that the map is rotated and north is given by the north arrow (Visual) or the stated bearing (Tabular).

\begin{figure}[h]
\centering
\begin{tcolorbox}[enhanced, colback=white, colframe=black!25, boxrule=0.5pt, arc=2pt,
  left=5pt, right=5pt, top=3pt, bottom=3pt, fontupper=\ttfamily\scriptsize]
\textsf{\textit{[Image 1: map]}}\quad\textsf{\textit{[Image 2: UAV image]}}\\[2pt]
You are given two images of the same area. Image 1 is an OpenStreetMap map, drawn north-up (north is the top of the map). Image 2 is an aerial UAV (drone) photo; it can be rotated arbitrarily relative to the map and covers only part of the map area.\\
One building is marked on the map. Four buildings are marked and labelled A, B, C and D in the UAV image.\\
Question: Which labelled building in the UAV image is the building marked on the map?\\
Options:\\
A. Building A\\
B. Building B\\
C. Building C\\
D. Building D\\
\textbf{Think step by step, then end with Answer: <letter>.}
\end{tcolorbox}
\vspace{-4pt}
\caption{A complete T1 request in the Visual version. Only the bold line differs from the dataset record.}
\label{fig:eval_prompt_example}
\end{figure}

\subsection{Model Serving and Decoding}
\paragraph{Serving.}
We use an OpenAI-compatible chat-completions client where supported. The seven higher-cost API models and Minimax-01 are accessed through OpenRouter, with each model pinned to a single upstream provider and fallback routing disabled; Qwen VL Max and Qwen VL Plus are accessed through the OpenAI-compatible endpoint of Alibaba Cloud Model Studio. Qwen2.5-VL-7B and Qwen2.5-VL-32B are served locally in bfloat16 with vLLM on NVIDIA A100 (40\,GB) GPUs, with the context extended to 128K tokens by YaRN rope scaling as documented for these models, so that long Tabular prompts are not truncated. GeoChat~\citep{kuckreja2024geochat} is evaluated on the Visual version only, with its released inference code, \texttt{llava\_v1} template, and preprocessing (padding to a square and resizing to 504\,px). Because it accepts a single image, the map and the UAV image are placed side by side on one canvas under the headers ``Image~1: map (north-up)'' and ``Image~2: UAV'', so the question text is unchanged.

\paragraph{Decoding.}
Models without built-in reasoning decode greedily (temperature~0) with a budget of 4,096 output tokens. Reasoning-enabled runs (GPT-5, GPT-5.5, and the Claude models) use a total budget of 16,384 tokens shared by reasoning and the visible answer, with the provider's default temperature. We request medium reasoning effort where supported. Hidden reasoning is never parsed; only the final visible message is scored. GeoChat decodes greedily with up to 1,024 new tokens.

\subsection{Answer Parsing}
The parser is deterministic and identical for all models. After removing Markdown emphasis, it takes the text after the \emph{last} occurrence of \texttt{Answer:} (case-insensitive) up to the end of that line, so a model may revise an earlier answer while reasoning, and collects the standalone uppercase letters A--D in it (``C'', ``(C)'', and ``Building C'' all yield C). A response without an answer line is accepted only if it consists solely of option letters and separators (e.g., ``C'' or ``A, D''). A single-answer prediction is valid only if exactly one distinct letter is found, so hedged answers such as ``B or D'' are invalid; a T3 prediction is the set of letters found and must be non-empty. The reasoning text is never searched for letters, because chain-of-thought responses mention every option while comparing them.

\subsection{Supplementary Results}
\paragraph{Scores on the nested Test-0.8K subset.}
The seven higher-cost API models are scored on Test-0.8K only. For comparison, Table~\ref{tab:test08} shows models with scores on both Test-3.2K and its nested Test-0.8K subset. The reported overall scores change by at most 2.6 percentage points. {The Gemma 3 scores reported in Tables~\ref{tab:results_visual}--\ref{tab:results_tabular} are on Test-3.2K.}

\begin{table}[h]
\centering\scriptsize\setlength{\tabcolsep}{4pt}
\caption{Overall accuracy (\%) for models with scores on both Test-3.2K (3,200 questions) and its nested Test-0.8K subset (800 questions), which the higher-cost API models use.}
\label{tab:test08}
\begin{tabular}{l|cc|cc}
\toprule
& \multicolumn{2}{c|}{\textbf{Visual}} & \multicolumn{2}{c}{\textbf{Tabular}} \\
\textbf{Model} & \textbf{3.2K} & \textbf{0.8K} & \textbf{3.2K} & \textbf{0.8K} \\
\midrule
Qwen VL Max        & 34.2 & 32.9 & 33.1 & 32.4 \\
Minimax-01         & 34.3 & 33.5 & 35.6 & 36.3 \\
Qwen VL Plus       & 25.4 & 26.1 & 24.9 & 22.9 \\
Qwen2.5-VL-32B     & 23.0 & 23.4 & 31.8 & 34.4 \\
Qwen2.5-VL-7B      & 23.8 & 23.3 & 24.2 & 25.1 \\
GeoChat            & 20.9 & 20.6 & -- & -- \\
Qwen2.5-VL-32B FT  & 57.2 & 57.1 & 54.1 & 54.0 \\
Qwen2.5-VL-7B FT   & 47.5 & 48.0 & 45.7 & 46.1 \\
\bottomrule
\end{tabular}
\end{table}

\paragraph{Single-view ablations.}
To test whether questions can be answered from one view, we withhold the map (UAV-only) or the UAV image (map-only, Visual raster or Tabular), keeping the question and options unchanged. Table~\ref{tab:blind} shows that every model, including the fine-tuned one, stays near chance: no model exceeds it by more than 0.7 points. Refusals, which are scored as wrong, can push scores below chance.

\begin{table}[!b]
\centering\scriptsize\setlength{\tabcolsep}{4pt}
\caption{Single-view ablations, overall accuracy (\%). UAV-only withholds the map; map-only withholds the UAV image. GPT-5 and Opus on Test-0.8K, Qwen on Test-3.2K. \textbf{Chance}: expected accuracy of uniform random guessing among the options, 22.8\% overall (Table~\ref{tab:results_visual}).}
\label{tab:blind}
\begin{tabular}{l|ccc}
\toprule
\textbf{Model} & \textbf{UAV-only} & \textbf{Map-only (Visual)} & \textbf{Map-only (Tabular)} \\
\midrule
GPT-5              & 19.1 & 20.4 & 23.1 \\
Claude Opus 4.7    & 21.0 & 20.5 & 18.1 \\
Qwen2.5-VL-32B     & 21.7 & 23.5 & 19.8 \\
Qwen2.5-VL-32B FT  & 21.7 & 22.5 & 23.2 \\
\midrule
Chance             & 22.8 & 22.8 & 22.8 \\
\bottomrule
\end{tabular}
\end{table}

\end{document}